\documentclass{article} %
\usepackage{iclr2027_conference,times}

\usepackage{amsmath,amsfonts,bm}

\usepackage{hyperref}
\usepackage{url}

\usepackage{makecell}
\usepackage{tabularx}
\usepackage{multirow}
\usepackage{booktabs}
\usepackage{graphicx}
\usepackage{subcaption}
\usepackage{float}
\usepackage{needspace}
\usepackage{xcolor}
\usepackage{colortbl}
\usepackage{tikz}
\usepackage{pgfplots}
\usepackage{wrapfig}

\pgfplotsset{compat=1.17}
\usetikzlibrary{positioning,arrows.meta,fit}
\usepackage{pifont}

\definecolor{anyviarow}{HTML}{EDF4F9}
\definecolor{anyviaink}{HTML}{315F7D}
\newcommand{\baseours}[2]{#1\,/\,\textbf{#2}}
\newcommand{\anyvialabel}{\textcolor{anyviaink}{+AnyVIA}}
\newcommand{\ms}[2]{#1\textsubscript{$\pm$#2}}
\newcommand{\msours}[3]{\mbox{#1\textsubscript{$\pm$#2}\,{\scriptsize\textcolor{anyviaink}{(#3)}}}}

\title{AnyVIA: A Universal Visible-Infrared\\Adapter for UAV Perception}

\author{%
\textbf{He Yao\textsuperscript{1}, Yujie Lu\textsuperscript{1},
Yisong Liu\textsuperscript{1}, Lingzhu Deng\textsuperscript{1},}
\textbf{Shixi Yao\textsuperscript{2}, Junlong Cheng\textsuperscript{1}, Min Zhu\textsuperscript{1}}\\[3pt]
\textnormal{\textsuperscript{1}\,College of Computer Science, Sichuan University}\\
\textnormal{\textsuperscript{2}\,College of Electronic and Information Engineering,}\\
\textnormal{\phantom{\textsuperscript{2}\,}Nanjing University of Aeronautics and Astronautics}%
}

\iclrfinalcopy %
\begin{document}

\maketitle
\lhead{Accepted at the International Conference on Learning Representations (ICLR 2027)}

\begin{abstract}
Vision foundation models (VFMs) provide transferable representations. However, aerial visible-infrared (VI) perception benefits from jointly modeling the complementary cues present in visible and infrared imagery. Most VFMs are pretrained primarily on RGB data and are not explicitly optimized for such cross-spectral modeling. Pretraining a dedicated aerial VI VFM is constrained by the cost of collecting large numbers of cross-spectrally registered image pairs, while existing VI adapters are typically tied to particular encoders and tasks. We introduce AnyVIA, a 299K-parameter encoder-agnostic adapter that transforms and spatially upsamples frozen VFM features for aerial VI perception. AnyVIA is pretrained once and then reused in frozen form across heterogeneous VFMs and downstream tasks. For each modality, a Raw Guidance Encoder (RGE) derives attention queries and keys solely from the input image, while host features enter only as values. This design decouples AnyVIA's learned weights from the host feature. During pretraining, shared box prompts anchor both modalities to the same objects, while a directional consistency objective aligns refined feature directions with those of frozen host features extracted from corresponding higher-resolution crops. To provide dense supervision for cross-spectral representation learning, we further construct UAVRGBT235K, a pretraining resource for unmanned aerial vehicle (UAV) VI adaptation. It comprises 117{,}668 image pairs and 7.15 million automatically generated instance masks, substantially expanding the object-level annotations available for aerial VI pretraining. Across eight held-out UAV benchmarks spanning five perception tasks, the frozen AnyVIA yields improvements for diverse encoders. These results suggest that AnyVIA offers a scalable and reusable alternative to pretraining a dedicated VFM for aerial VI perception.
\end{abstract}

\section{Introduction}
\label{sec:intro}
Visible-infrared (VI) perception from unmanned aerial vehicles (UAVs) has been studied across a range of aerial tasks, including object detection \citep{sun2022drone}, semantic segmentation \citep{lee2024caltech}, salient object detection \citep{song2023modality},
camouflaged object detection \citep{liu2025visible}, object tracking \citep{zhang2022visible}, and crowd counting \citep{peng2020rgb}. Task-specific UAV VI
methods have made substantial progress in these settings, but their specialized designs
limit generalization to new tasks and scenes. Vision foundation models (VFMs)
\citep{radford2021clip,oquab2023dinov2,tschannen2025siglip2} offer a general-purpose
alternative because they provide transferable features across visual tasks.

\begin{figure}[t]
	\centering
	\includegraphics[width=\linewidth]{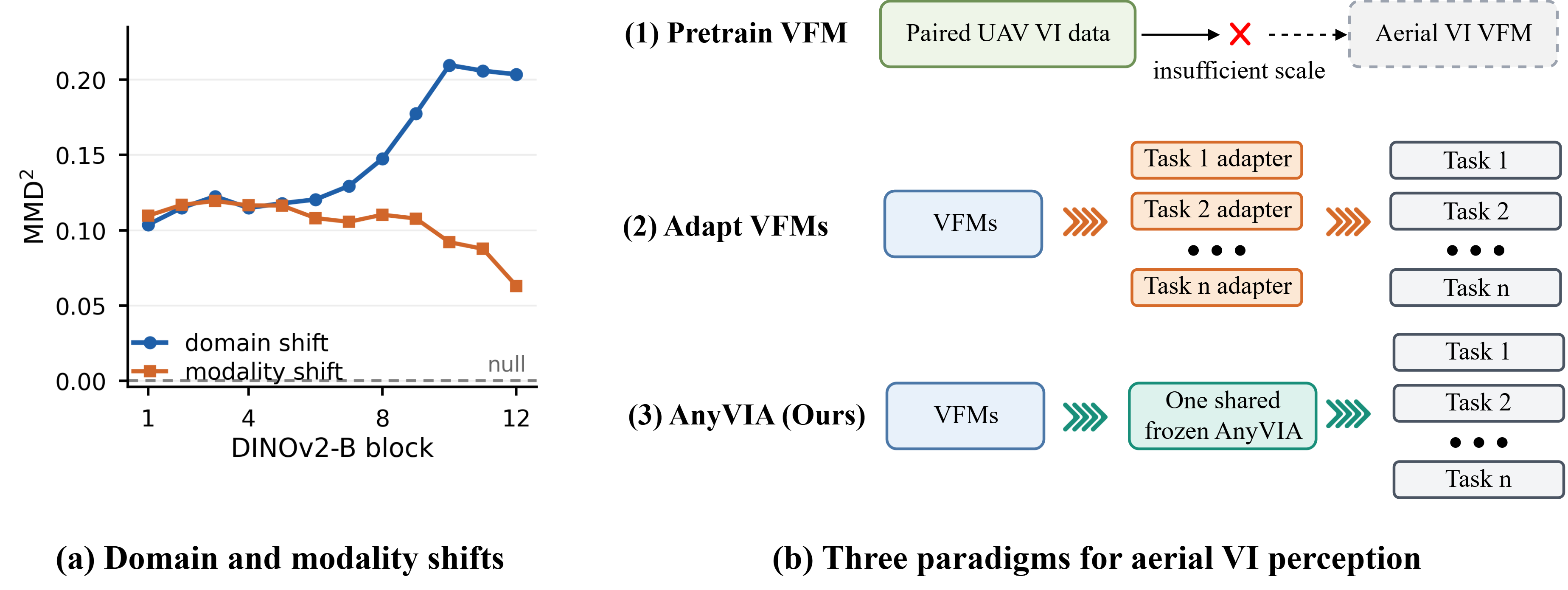}
	\caption{\textbf{Motivation for AnyVIA.} (a) Block-wise MMD$^2$ between frozen RGB-pretrained DINOv2-B features from $1{,}500$	natural images and $1{,}500$ aerial VI pairs (domain shift), and between the visible and infrared streams of the same aerial pairs (modality shift). The dashed line denotes a same-domain null obtained by splitting either domain into two halves. The increasing domain shift in deeper blocks motivates adaptation to aerial VI imagery. (b) Three paradigms for aerial VI perception. Existing paired UAV VI datasets remain modest in scale relative to modern VFM pretraining data, while task-specific VI adaptation typically learns an adapter for each downstream task. AnyVIA is pretrained once and reused, frozen, across VFMs and downstream tasks.}
	\label{fig:teaser}
\end{figure}

Aerial VI perception benefits from complementary visible and infrared cues, yet most generic
VFMs are pretrained predominantly on RGB natural-image data and are not designed to model
cross-spectral differences. The discrepancy between frozen DINOv2-B features extracted from
natural and aerial VI images grows with depth (Fig.~\ref{fig:teaser}(a)), while visible and
infrared representations remain distributionally distinct throughout the encoder. A dedicated
aerial VI VFM could address both shifts, but training such a model from scratch requires
large-scale paired data and substantial computation. Paired UAV VI imagery is costly to
acquire because it requires calibrated dual-sensor platforms and cross-spectral registration,
leaving existing public datasets modest in scale relative to modern VFM pretraining data.
A more scalable alternative is to retain existing VFMs and learn a compact VI feature
transformation. However, existing VI adapters are optimized for a particular encoder and
downstream objective. Changing either typically requires retraining
(Fig.~\ref{fig:teaser}(b)).

We introduce AnyVIA, a $299$K-parameter encoder-agnostic VI adapter that jointly transforms
and spatially upsamples frozen VFM features. AnyVIA is pretrained once and then reused in
frozen form across encoders and tasks. For each modality, a Raw Guidance Encoder (RGE) derives attention queries and keys from the raw image, while the host features enter the transformation only as values. \textcolor{black}{Fixed-width guidance features and projection-free values} decouple the learnable weights from the host feature dimension, allowing the same adapter to process heterogeneous encoders. The two modality branches are jointly pretrained through shared-prompt mask supervision, which couples their predictions around common objects, and directional consistency, which aligns the refined feature directions with frozen host features extracted from corresponding higher-resolution crops. We pretrain AnyVIA on UAVRGBT235K, an aerial VI pretraining resource that we construct from $117{,}668$ image pairs drawn from public datasets. We enrich their sparse source annotations with $7.15$M instance masks generated by SAM2 \citep{ravi2024sam2}, substantially expanding the dense object-level supervision available for aerial cross-spectral adaptation.

Our contributions are summarized as follows: (i) We introduce AnyVIA, an encoder-agnostic VI
feature adapter that transforms and spatially upsamples frozen VFM features and can be reused
in frozen form across encoders and tasks. (ii) We decouple the adapter’s learnable parameters from the host feature dimension \textcolor{black}{using fixed-width guidance features and projection-free values}, and jointly pretrain its two modality branches with shared-prompt mask supervision and directional consistency. (iii) We construct UAVRGBT235K, an aerial VI pretraining resource containing $117{,}668$ public image pairs and $7.15$M SAM2-generated instance masks. (iv) Across eight UAV benchmarks disjoint from the pretraining data and spanning five tasks, we demonstrate that a single frozen AnyVIA transfers across diverse encoders.

\section{Related Work}
\label{sec:relate}
\subsection{Foundation Models for Aerial and Spectral Perception}
Remote-sensing foundation models such as RingMo \citep{sun2022ringmo} and SkySense
\citep{guo2024skysense} learn transferable representations from large-scale remote-sensing
data, while RingMo-Aerial \citep{diao2025ringmo} specifically targets the characteristics
of aerial imagery. Models for spectral perception follow several different
designs. M-SpecGene \citep{zhou2025m} learns RGBT representations through Siamese masked
autoencoding. MMPedestron \citep{zhang2024mmpedestron} jointly trains a unified encoder over
dynamic combinations of RGB, infrared, depth, LiDAR, and event inputs. InfMAE
\citep{liu2024infmae} performs self-supervised pretraining on infrared imagery, whereas UNIP
\citep{zhang2025unip} targets infrared perception through attention-pattern distillation on
mixed RGB--infrared data. These approaches strengthen the encoder itself. AnyVIA instead
retains host encoders and learns a compact VI feature transformation that can be reused in frozen form.

\subsection{Visible--Infrared Adaptation and Fusion}
VFMs provide transferable representations for recognition and dense prediction.
Representative families include vision--language models such as CLIP
\citep{radford2021clip} and SigLIP2 \citep{tschannen2025siglip2}, self-supervised encoders
such as DINOv2 \citep{oquab2023dinov2} and DINOv3 \citep{simeoni2025dinov3}, and promptable
segmentation models such as SAM \citep{kirillov2023segmentanything}, SAM2
\citep{ravi2024sam2}, and SAM3 \citep{carion2025sam3}. These predominantly RGB-pretrained
representations do not explicitly model visible--infrared spectral differences.
UniRGB-IR \citep{yuan2025unirgb} augments a frozen RGB-pretrained VFM through adapter tuning,
while StitchFusion \citep{li2025stitchfusion} propagates information between pretrained
modality encoders during encoding. CMX \citep{zhang2023cmx} performs cross-modal feature
rectification and fusion, and C2Former \citep{yuan2024c2former} learns calibrated cross-modal
interactions for RGB-IR detection. These methods optimize fusion or adaptation components for
a selected encoder and downstream setting. AnyVIA instead pretrains one compact feature
adapter and keeps it frozen across host encoders and tasks.

\subsection{Encoder-Agnostic Feature Upsampling}
Feature upsampling provides a closely related line of research. JAFAR \citep{couairon2025jafar} reconstructs features at arbitrary target resolutions, while AnyUp
\citep{wimmer2026anyup}, NAF \citep{chambon2026naf}, and RaysUp \citep{ding2026raysup} investigate upsampling across heterogeneous feature representations. These methods primarily reconstruct spatially denser feature maps from a single image stream. AnyVIA jointly transforms and spatially upsamples visible and infrared features for aerial VI
adaptation. Its VI-specific pretraining enables one frozen adapter to transfer across host
encoders and downstream tasks.

\section{Method}
\label{sec:method}
\subsection{Overview}
\begin{figure}[t]
\centering
\includegraphics[width=\linewidth]{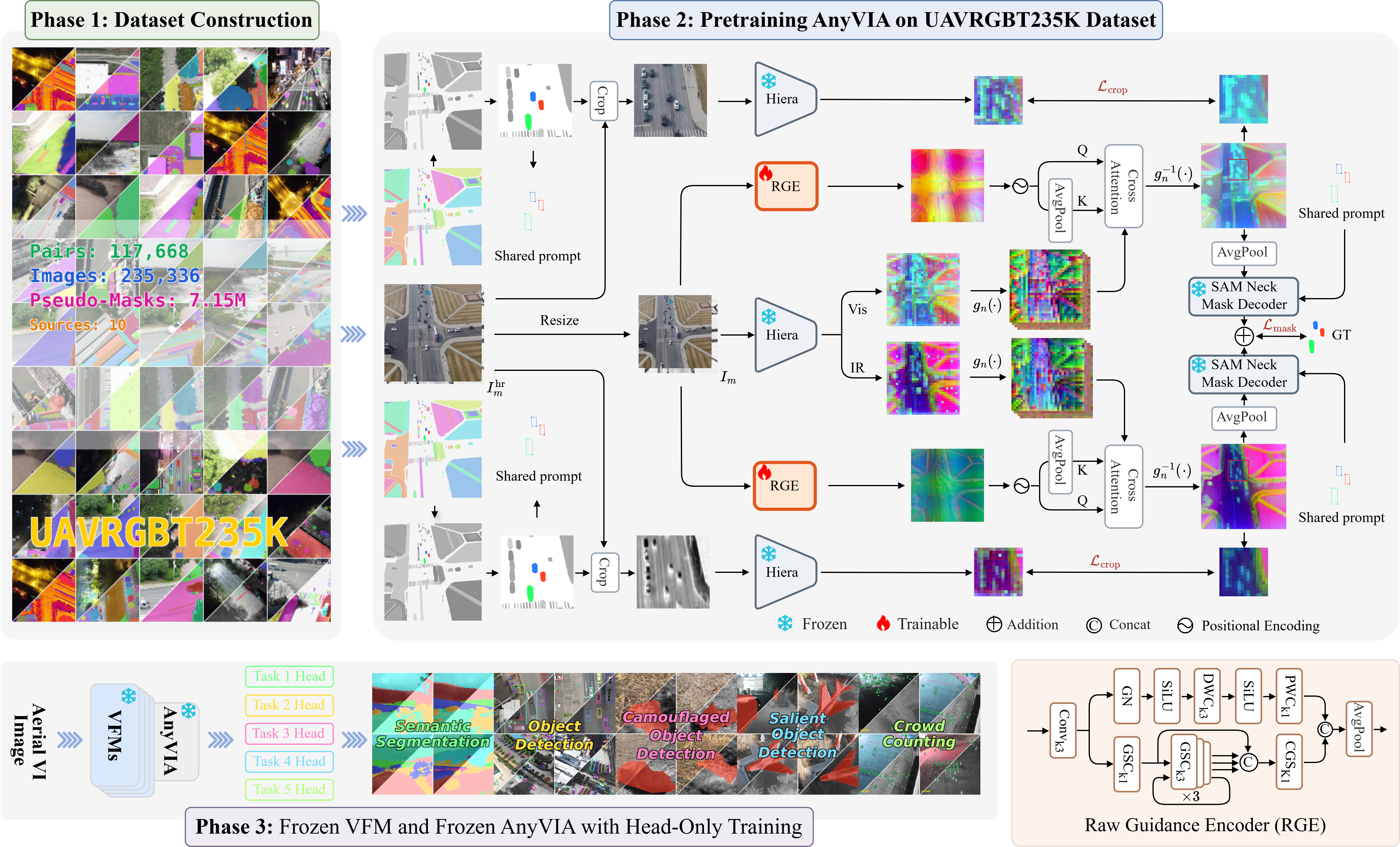}
\caption{\textbf{Overview of AnyVIA.}
\textbf{Phase 1} assembles ten public UAV VI sources into UAVRGBT235K and enriches their
sparse annotations with shared instance masks generated by frozen SAM2.
\textbf{Phase 2} jointly pretrains the two RGEs using SAM2's frozen Hiera-B$+$ trunk as
the host encoder. Each RGE derives queries and pooled keys from its modality's image,
while grouped encoder features provide the values. CrossAtten refines these features,
which are average pooled and decoded by SAM2's frozen neck and mask decoder under a
shared box prompt. The two modalities' mask logits are summed and supervised with $\mathcal L_{\mathrm{mask}}$. $\mathcal L_{\mathrm{crop}}$ compares refined feature windows with frozen host features
from corresponding higher-resolution crops of the same modality via cosine similarity.
\textbf{Phase 3} reuses the same pretrained AnyVIA across VFMs and UAV tasks.}
\label{fig:method}
\end{figure}

Our goal is to learn VI adaptation once and reuse it across frozen vision encoders and UAV
tasks. AnyVIA combines an encoder-agnostic architecture with VI pretraining
(Fig.~\ref{fig:method}). A separate RGE learns spatial aggregation weights from each
modality's raw image, independently of the host encoder's feature channels. The two
branches are jointly pretrained on UAVRGBT235K by decoding their features under shared
object prompts and supervising the sum of their mask predictions. A directional
consistency loss aligns each modality's refined feature directions with those of frozen host
features from the same image region. The pretrained adapter is then reused across frozen
encoders and UAV tasks.

\subsection{UAVRGBT235K}
\label{sec:data}
We construct UAVRGBT235K as an aerial VI pretraining resource by standardizing ten public UAV
VI sources into $117{,}668$ image pairs. To expand their sparse source annotations, mostly a
handful of boxes per image, into dense object-level supervision shared across modalities, we
annotate each pair using frozen SAM2 \citep{ravi2024sam2}. Two branches
run on every image, one prompted by the source boxes and one unprompted. The two mask sets are
merged within each modality, and the resulting visible and infrared mask annotations are
combined in the visible-image coordinate frame. UAVRGBT235K contains $7{,}154{,}516$ instance
masks, $60.8$ per pair. App.~\ref{app:dataset} gives the
per-source composition and the annotation pipeline.

\subsection{AnyVIA}
\label{sec:anyvia}
AnyVIA refines visible and infrared features using spatial aggregation weights derived
from each modality's raw image.
For modality $m\in\{v,r\}$, let $I_m\in\mathbb{R}^{3\times H\times W}$ be the resized image
fed to a frozen encoder $\phi$, and let
$F_m=\phi(I_m)\in\mathbb{R}^{C\times h\times w}$ denote its spatial feature map.
For each modality, an RGE supplies the attention queries and keys, while
$F_m$ provides the values without a learned projection. The resulting features
$\hat F_m\in\mathbb{R}^{C\times 2h\times 2w}$ retain the host's channel dimension at a
finer spatial resolution.

The two RGEs use the same architecture with independent parameter sets. Each RGE starts
with a stem \textcolor{black}{$Z_m=\operatorname{Conv}_{3\times3}(I_m)$} that maps the image to $D$ channels.
The stem output feeds the detail and context paths (Fig.~\ref{fig:method}).

The detail path extracts local spatial cues through depthwise filtering and pointwise
channel mixing:
\begin{equation}
B_m^{\mathrm{detail}}=
\bigl(\operatorname{PWConv}_{1\times1}\circ\operatorname{SiLU}
\circ\operatorname{DWConv}_{3\times3}\circ\operatorname{SiLU}
\circ\operatorname{GN}\bigr)(Z_m).
\label{eq:rge_detail}
\end{equation}
Here $\circ$ denotes function composition, and DWConv and PWConv denote depthwise and
pointwise convolutions, respectively \citep{chollet2017xception}. The final pointwise
convolution projects the detail features from $D$ to $D/2$ channels.

The context path gathers information over progressively larger neighborhoods through
successive convolutions.
The initial projection $U_m^0=\operatorname{GSC}_{1\times1}(Z_m)$ reduces the channel
width to $D/2$. The cascade $U_m^j=\operatorname{GSC}_{3\times3}^{j}(U_m^{j-1})$,
$j=1,2,3$, maintains this width.
These features are aggregated as
\begin{equation}
B_m^{\mathrm{context}}=\operatorname{CGS}_{1\times1}
\!\left(U_m^0\Vert U_m^1\Vert U_m^2\Vert U_m^3\right),
\label{eq:rge_context}
\end{equation}
where $\operatorname{GSC}$ and $\operatorname{CGS}$ denote GN--SiLU--Conv and
Conv--GN--SiLU, respectively, and $\Vert$ denotes channel concatenation. The output projection maps the concatenated
$2D$ channels to $D/2$.
We concatenate the two $D/2$-channel outputs and average-pool the result to a spatial
resolution of $2h\times2w$. To incorporate relative spatial relationships into
content-based attention, we apply 2D rotary positional encoding \citep{heo2024ropevit} to
obtain the guidance field:
\begin{equation}
G_m=\operatorname{RoPE}\!\left(\operatorname{AvgPool}_{2h,2w}
\!\left(B_m^{\mathrm{context}}\Vert B_m^{\mathrm{detail}}\right)\right)
\textcolor{black}{\in\mathbb{R}^{D\times2h\times2w}}.
\label{eq:guidance}
\end{equation}

A parameter-free fold $g_n(\cdot)$ partitions $F_m$ into $n=\lceil C/D\rceil$ channel groups,
zero-pads the last group to width $D$, and stacks them along the batch dimension to obtain
$g_n(F_m)\in\mathbb{R}^{n\times D\times h\times w}$. \textcolor{black}{All groups within a modality share
$G_m$}, which supplies queries at resolution $2h\times2w$ and pooled keys at $h\times w$,
yielding
\begin{equation}
\hat F_m=g_n^{-1}\!\left(\operatorname{CrossAtten}\!\left(
G_m,\operatorname{AvgPool}_{h,w}(G_m),g_n(F_m)\right)\right).
\label{eq:attn}
\end{equation}
Here $\operatorname{CrossAtten}$ performs cross-scale neighborhood aggregation using neighborhood attention \citep{hassani2023neighborhood}, and
$g_n^{-1}(\cdot)$ restores the original channel order and removes padding.
The head assignment and neighborhood configuration are detailed in
App.~\ref{app:cross_attention}.

The RGEs derive fixed-width guidance features from raw images using parameters independent of the host feature dimension. The RGEs derive fixed-width guidance features from raw images using parameters independent of the host feature dimension. Projection-free attention preserves this independence throughout the adapter, allowing the same weights to be reused across encoders. Folding defines the value grouping and channel-to-head assignment. For downstream evaluation, the visible and infrared outputs are fused by parameter-free elementwise addition, $F_{\mathrm{VI}}=\hat F_v+\hat F_r$.

\subsection{Pretraining pipeline}
\label{sec:pretrain}
We jointly pretrain the two RGEs on UAVRGBT235K with shared-prompt mask supervision and
a directional consistency loss. We use SAM2, whose Hiera-B$+$ trunk serves as the host
encoder. The trunk, feature-pyramid neck, prompt encoder,
and mask decoder remain frozen.

For each sampled instance mask $Y$, we derive a box prompt $b$ and condition both modality
branches on the same prompt. Average pooling returns the refined features
to the host feature resolution, and the frozen neck and mask-decoding path $\mathcal D$
produce per-modality mask logits $\hat M_m$. We sum these predictions before applying
mask supervision:
\begin{equation}
\hat M_m=\mathcal D\!\left(\operatorname{AvgPool}_{h,w}(\hat F_m),b\right),\qquad
\hat M=\hat M_v+\hat M_r.
\label{eq:shared_prompt}
\end{equation}
We use the original SAM2 loss \citep{ravi2024sam2}, written as
\begin{equation}
\mathcal L_{\mathrm{mask}}
=\mathcal L_{\mathrm{SAM2}}(\hat M,Y).
\label{eq:mask_loss}
\end{equation}
Supervising their summed logits couples the two RGEs through a common object target,
while each RGE learns guidance from its own modality.

We further constrain feature directions within each modality using the frozen host as a
reference. For each image pair, the sampled instance masks identify a foreground location
around which we select a fixed-size window $\Omega$, shared by both modalities.
We extract the corresponding crop from $I_m^{\mathrm{hr}}$, the higher-resolution
counterpart of $I_m$, and encode it with $\phi$.
The resulting reference map and the
window of $\hat F_m$ cover the same image region at the same spatial sampling density.
Writing the refined feature window as $S_{m,\Omega}=\hat F_m[\Omega]$ and its reference as
$T_{m,\Omega}=\phi(\operatorname{crop}_{\Omega}(I_m^{\mathrm{hr}}))$, we minimize the
directional consistency loss
\begin{equation}
\mathcal L_{\mathrm{crop}}
=\mathbb E_{m,\Omega,p}\!\left[
1-\cos\!\left(S_{m,\Omega}[p],T_{m,\Omega}[p]\right)
\right],
\label{eq:crop}
\end{equation}
where $p$ indexes positions within $\Omega$ and cosine similarity is computed over channels.
This loss aligns feature directions independently of their magnitudes.
The total training loss is
\begin{equation}
\mathcal L=\mathcal L_{\mathrm{mask}}+2.8\,\mathcal L_{\mathrm{crop}}.
\end{equation}

App.~\ref{app:anyvia} provides the module configuration, optimization settings,
and feature--crop alignment.

\section{Experiments}
\label{sec:experiments}

We evaluate the transfer of a single frozen AnyVIA across five UAV perception tasks and encoders with heterogeneous pretraining, compare it with generic feature upsamplers and task-specific VI adapters, and conduct ablation studies and end-to-end efficiency analyses.

\subsection{Experimental setup}
\label{sec:exp_setup}
\subsubsection{Datasets}
We evaluate on eight public UAV VI benchmarks, all disjoint from UAVRGBT235K. CART
\citep{lee2024caltech} and Kust4K \citep{ouyang2025rgb} provide semantic segmentation.
UAV RGB-T 2400 \citep{song2023modality} and VIAC \citep{liu2025visible} cover salient and
camouflaged object detection, respectively. DroneRGBT \citep{peng2020rgb} is used for
crowd counting. KUSTDrone \citep{wang2025mgsanet} and UAV-CB
\citep{huang2026uavcb} use horizontal bounding boxes, while ATR-UMOD
\citep{chen2025fusion} uses oriented bounding boxes.

\subsubsection{Evaluation metrics}
We report mIoU for semantic segmentation, $S_\alpha$, $F_\beta^w$, MAE, and
$E_\phi^{\mathrm{adp}}$ for salient and camouflaged object detection, MAE and RMSE for
crowd counting, and mAP for object detection.

\subsubsection{Implementation details}
Base and +AnyVIA share preprocessing, additive VI fusion, task heads, and training schedules.
\textcolor{black}{In the default transfer setting,} the encoder and AnyVIA remain frozen during
downstream training.
We train all downstream models for 20 epochs with a batch size of 16. AdamW learning rates are
$2\times10^{-4}$ for mask prediction and counting, and $1\times10^{-4}$ for detection. For detection,
we also use an exponential moving average of model weights. Inputs are $512\times512$
for mask prediction, $512\times640$ for counting, and $448\times448$ for detection.
Tabs.~\ref{tab:seg_main}--\ref{tab:count_main} and \ref{tab:ablation_main} report the mean and sample standard deviation over \textcolor{black}{three seeds}. The other experiments use a single seed.

\begin{table}[!htbp]
	\centering
	\caption{\textbf{Semantic segmentation performance on CART and Kust4K.} The metric is mIoU.}
	\label{tab:seg_main}
	\vspace{-8pt}
	\footnotesize
	\begin{tabular}{@{}l l >{\columncolor{anyviarow}}l l >{\columncolor{anyviarow}}l@{}}
		\toprule
		\multirow{2}{*}{Encoder} & \multicolumn{2}{c}{CART} & \multicolumn{2}{c}{Kust4K} \\
		\cmidrule(lr){2-3}\cmidrule(l){4-5}
		& Base & \anyvialabel & Base & \anyvialabel \\
		\midrule
		SigLIP2-B & \ms{52.25}{0.74} & \msours{58.08}{1.32}{+5.83} & \ms{46.61}{0.14} & \msours{52.40}{0.21}{+5.79} \\
		CLIP ViT-B & \ms{49.48}{0.78} & \msours{51.21}{0.71}{+1.73} & \ms{37.17}{0.02} & \msours{40.97}{0.43}{+3.80} \\
		CLIP RN50 & \ms{31.64}{0.28} & \msours{33.54}{0.68}{+1.90} & \ms{36.32}{0.42} & \msours{38.35}{0.51}{+2.03} \\
		DINOv2-B & \ms{57.43}{0.74} & \msours{61.92}{0.74}{+4.49} & \ms{55.21}{0.11} & \msours{58.25}{0.12}{+3.03} \\
		Franca-B & \ms{59.97}{0.90} & \msours{61.47}{0.28}{+1.51} & \ms{53.78}{0.07} & \msours{56.28}{0.10}{+2.50} \\
		DINOv2-R-B & \ms{58.85}{0.87} & \msours{59.70}{0.49}{+0.85} & \ms{53.90}{0.03} & \msours{56.09}{0.45}{+2.18} \\
		\bottomrule
	\end{tabular}
\end{table}

\subsection{Transfer across downstream tasks}
\label{sec:transfer}
\subsubsection{Semantic segmentation}
For semantic segmentation, plain ViTs use a $1\times1$ classifier on the final feature
map. For hierarchical encoders, we fold the last three feature maps to 256 channels
without learned parameters, align and sum them, and then apply a $3\times3$ convolution,
ReLU, and a $1\times1$ classifier. Tab.~\ref{tab:seg_main} reports AnyVIA with SigLIP2-B
\citep{tschannen2025siglip2}, CLIP ViT-B and CLIP RN50 \citep{radford2021clip},
DINOv2-B \citep{oquab2023dinov2}, Franca-B \citep{venkataramanan2026franca},
and DINOv2-R-B \citep{darcet2024registers}. AnyVIA improves mIoU for all six backbones on both CART and Kust4K. SigLIP2-B shows the largest gains, \textcolor{black}{$5.83$ and $5.79$} points, respectively. With the multilevel head, CLIP RN50 gains \textcolor{black}{$1.90$ and $2.03$} points. Among plain ViTs, DINOv2-B gains \textcolor{black}{$4.49$} on CART and CLIP ViT-B gains \textcolor{black}{$3.80$} on Kust4K.

\subsubsection{Salient object detection}
For salient object detection on UAV RGB-T 2400, the task head projects each selected
feature level to 64 channels, aligns and concatenates the maps, and applies a $1\times1$
fusion layer, two depthwise-separable convolutions, and a binary predictor. It
reads the final map of plain encoders or the last three levels of hierarchical encoders.
Tab.~\ref{tab:sod_main} reports seven backbones, including
\mbox{DINOv3-B~\citep{simeoni2025dinov3}} and \mbox{Swin-B~\citep{liu2021swin}}. AnyVIA improves all four metrics for \textcolor{black}{six of the seven backbones}. With Swin-B, $F_\beta^w$ decreases by \textcolor{black}{$0.06$} and the other three metrics improve. CLIP ViT-B shows the largest gains in $S_\alpha$ (\textcolor{black}{$+5.28$}) and $F_\beta^w$ (\textcolor{black}{$+9.45$}), together with the largest MAE decrease (from \textcolor{black}{$2.69$ to $2.10$}) and the largest $E_\phi^{\mathrm{adp}}$ increase (\textcolor{black}{$+6.96$}).

\begin{table}[t]
	\centering
	\footnotesize
	\setlength{\tabcolsep}{4pt}
	\caption{\textbf{Salient object detection performance on UAV RGB-T 2400.}}
	\label{tab:sod_main}
	\vspace{-8pt}
	\renewcommand{\arraystretch}{0.97}
	\begin{tabular}{@{}p{1.75cm}p{1.3cm}*{4}{p{2.3cm}}@{}}
		\toprule
		Encoder & Setting & $S_\alpha\uparrow$ & $F_\beta^w\uparrow$ & MAE$\downarrow$ & $E_\phi^{\rm adp}\uparrow$ \\
		\midrule
		CLIP ViT-B & Base & \ms{69.07}{0.34} & \ms{34.07}{0.80} & \ms{2.69}{0.07} & \ms{64.02}{0.89} \\
		\rowcolor{anyviarow}
		& \anyvialabel & \msours{74.36}{0.26}{+5.28} & \msours{43.52}{0.55}{+9.45} & \msours{2.10}{0.05}{$-$0.59} & \msours{70.98}{0.13}{+6.96} \\
		\addlinespace[1pt]
		SigLIP2-B & Base & \ms{77.29}{0.20} & \ms{49.08}{0.89} & \ms{1.80}{0.03} & \ms{72.79}{0.40} \\
		\rowcolor{anyviarow}
		& \anyvialabel & \msours{80.14}{0.70}{+2.85} & \msours{54.75}{2.24}{\textcolor{black}{+5.66}} & \msours{1.50}{0.07}{$-$0.30} & \msours{79.30}{0.93}{+6.51} \\
		\addlinespace[1pt]
		DINOv2-B & Base & \ms{80.15}{0.12} & \ms{54.62}{0.36} & \ms{1.41}{0.01} & \ms{77.32}{0.02} \\
		\rowcolor{anyviarow}
		& \anyvialabel & \msours{82.43}{0.74}{+2.28} & \msours{59.91}{2.26}{+5.29} & \msours{1.22}{0.06}{$-$0.19} & \msours{81.91}{1.45}{+4.59} \\
		\addlinespace[1pt]
		DINOv2-R-B & Base & \ms{80.03}{0.17} & \ms{54.45}{0.42} & \ms{1.43}{0.01} & \ms{77.69}{0.23} \\
		\rowcolor{anyviarow}
		& \anyvialabel & \msours{82.42}{0.40}{+2.39} & \msours{59.52}{0.77}{+5.07} & \msours{1.22}{0.03}{$-$0.21} & \msours{82.20}{0.84}{\textcolor{black}{+4.50}} \\
		\addlinespace[1pt]
		DINOv3-B & Base & \ms{80.34}{0.07} & \ms{55.07}{0.74} & \ms{1.36}{0.02} & \ms{76.90}{0.19} \\
		\rowcolor{anyviarow}
		& \anyvialabel & \msours{81.24}{0.75}{+0.89} & \msours{56.82}{1.58}{+1.75} & \msours{1.29}{0.06}{$-$0.07} & \msours{80.01}{0.95}{+3.11} \\
		\addlinespace[1pt]
		Franca-B & Base & \ms{79.84}{0.20} & \ms{53.62}{0.79} & \ms{1.47}{0.02} & \ms{76.39}{0.51} \\
		\rowcolor{anyviarow}
		& \anyvialabel & \msours{81.53}{0.14}{+1.69} & \msours{57.19}{1.12}{+3.57} & \msours{1.30}{0.01}{$-$0.17} & \msours{80.55}{0.64}{+4.16} \\
		\addlinespace[1pt]
		Swin-B & Base & \ms{81.93}{0.38} & \ms{57.77}{1.42} & \ms{1.51}{0.06} & \ms{80.53}{0.95} \\
		\rowcolor{anyviarow}
		& \anyvialabel & \msours{82.10}{0.64}{+0.17} & \msours{57.71}{2.27}{$-$0.06} & \msours{1.44}{0.04}{$-$0.07} & \msours{81.26}{0.65}{+0.73} \\
		\bottomrule
	\end{tabular}
\end{table}

\begin{table}[t]
	\centering
	\footnotesize
	\setlength{\tabcolsep}{4pt}
	\caption{\textbf{Camouflaged object detection on VIAC.}}
	\label{tab:cod_main}
	\vspace{-8pt}
	\renewcommand{\arraystretch}{0.97}
	\begin{tabular}{@{}p{1.75cm}p{1.3cm}*{4}{p{2.3cm}}@{}}
		\toprule
		Encoder & Setting & $S_\alpha\uparrow$ & $F_\beta^w\uparrow$ & MAE$\downarrow$ & $E_\phi^{\rm adp}\uparrow$ \\
		\midrule
		CLIP ViT-B & Base & \ms{86.84}{0.08} & \ms{72.16}{0.44} & \ms{2.94}{0.04} & \ms{85.80}{0.19} \\
		\rowcolor{anyviarow}
		& \anyvialabel & \msours{87.55}{0.10}{+0.71} & \msours{73.71}{0.72}{+1.55} & \msours{2.69}{0.06}{$-$0.25} & \msours{87.06}{0.47}{+1.26} \\
		\addlinespace[1pt]
		DINOv2-B & Base & \ms{90.97}{0.10} & \ms{80.48}{0.22} & \ms{1.78}{0.02} & \ms{89.80}{0.23} \\
		\rowcolor{anyviarow}
		& \anyvialabel & \msours{91.01}{0.13}{+0.04} & \msours{81.64}{0.65}{+1.16} & \msours{1.68}{0.02}{\textcolor{black}{$-$0.09}} & \msours{90.55}{0.34}{+0.75} \\
		\addlinespace[1pt]
		Swin-B & Base & \ms{90.08}{0.12} & \ms{79.52}{0.58} & \ms{2.01}{0.03} & \ms{89.57}{0.06} \\
		\rowcolor{anyviarow}
		& \anyvialabel & \msours{90.21}{0.34}{+0.13} & \msours{79.65}{1.41}{\textcolor{black}{+0.14}} & \msours{1.99}{0.08}{\textcolor{black}{$-$0.03}} & \msours{89.64}{0.17}{\textcolor{black}{+0.06}} \\
		\bottomrule
	\end{tabular}
\end{table}

\subsubsection{Camouflaged object detection}

For VIAC, we use the same task head as for UAV RGB-T 2400. Plain encoders provide
their final feature map, whereas hierarchical encoders provide their last three stages.
Tab.~\ref{tab:cod_main} compares CLIP ViT-B, DINOv2-B, and Swin-B. AnyVIA improves
all four metrics for each backbone. The $F_\beta^w$ gains are \textcolor{black}{$1.55$, $1.16$, and
$0.14$} points, respectively. CLIP ViT-B also gains \textcolor{black}{$1.26$} points in
$E_\phi^{\rm adp}$ and reduces MAE by \textcolor{black}{$0.25$}. For Swin-B, the gains are at most \textcolor{black}{$0.14$} points.

\begin{table}[!htbp]
	\centering
	\caption{\textbf{Object detection mAP on KUSTDrone, UAV-CB, and ATR-UMOD.}}
	\vspace{-8pt}
	\label{tab:det_main}
	\setlength{\tabcolsep}{3.2pt}
	\renewcommand{\arraystretch}{1.01}
	\footnotesize
	\begin{tabular}{@{}l l >{\columncolor{anyviarow}}l l >{\columncolor{anyviarow}}l l >{\columncolor{anyviarow}}l@{}}
		\toprule
		\multirow{2}{*}{Encoder} & \multicolumn{2}{c}{KUSTDrone} & \multicolumn{2}{c}{UAV-CB} & \multicolumn{2}{c}{ATR-UMOD} \\
		\cmidrule(lr){2-3}\cmidrule(lr){4-5}\cmidrule(l){6-7}
		& Base & \anyvialabel & Base & \anyvialabel & Base & \anyvialabel \\
		\midrule
		DINOv2-B & \ms{45.47}{0.08} & \msours{50.39}{0.32}{+4.93} & \ms{27.05}{0.30} & \msours{33.40}{1.50}{+6.36} & \ms{10.99}{0.17} & \msours{15.12}{0.27}{+4.12} \\
		DINOv3-B & \ms{45.50}{0.18} & \msours{48.28}{0.21}{+2.78} & \ms{26.22}{0.06} & \msours{30.37}{1.28}{+4.14} & \ms{8.60}{0.27} & \msours{12.75}{0.34}{+4.15} \\
		CLIP ViT-B & \ms{26.40}{0.06} & \msours{38.99}{0.22}{+12.59} & \ms{7.52}{0.22} & \msours{24.50}{0.43}{+16.98} & \ms{0.84}{0.08} & \msours{4.43}{0.20}{+3.59} \\
		SigLIP2-B & \ms{43.59}{0.44} & \msours{46.45}{0.26}{+2.86} & \ms{20.17}{1.00} & \msours{29.01}{1.23}{+8.85} & \ms{9.49}{0.36} & \msours{12.54}{0.32}{+3.05} \\
		CLIP RN50 & \ms{34.03}{0.18} & \msours{36.30}{0.19}{+2.27} & \ms{15.87}{0.38} & \msours{16.81}{0.30}{+0.94} & \ms{1.95}{0.06} & \msours{3.57}{0.24}{+1.61} \\
		Swin-B & \ms{28.68}{0.23} & \msours{32.95}{0.25}{+4.27} & \ms{9.10}{0.18} & \msours{12.34}{0.63}{+3.23} & \ms{1.37}{0.13} & \msours{2.74}{0.17}{+1.37} \\
		\bottomrule
	\end{tabular}
\end{table}

\subsubsection{Object detection}
For object detection, we use RF-DETR-S \citep{robinson2025rfdetr}. We freeze the encoder and
AnyVIA and optimize the \textcolor{black}{remaining} detector components. Tab.~\ref{tab:det_main} reports mAP for six
encoders on all three datasets. AnyVIA improves mAP for every encoder. CLIP ViT-B shows the largest gains on KUSTDrone (\textcolor{black}{$+12.59$}) and UAV-CB (\textcolor{black}{$+16.98$}). On ATR-UMOD, DINOv2-B reaches the highest mAP after adaptation among the six encoders, increasing from \textcolor{black}{$10.99$ to $15.12$}.

\begin{table}[t]
	\centering
	\caption{\textbf{Crowd counting on DroneRGBT.}}
	\vspace{-8pt}
	\label{tab:count_main}
	\setlength{\tabcolsep}{6pt}
	\renewcommand{\arraystretch}{1.01}
	\footnotesize
	\begin{tabular}{@{}l l >{\columncolor{anyviarow}}l l >{\columncolor{anyviarow}}l@{}}
		\toprule
		\multirow{2}{*}{Encoder} & \multicolumn{2}{c}{MAE$\downarrow$} & \multicolumn{2}{c}{RMSE$\downarrow$} \\
		\cmidrule(lr){2-3}\cmidrule(l){4-5}
		& Base & \anyvialabel & Base & \anyvialabel \\
		\midrule
		DINOv2-B & \ms{25.23}{4.69} & \msours{24.48}{4.38}{$-$0.76} & \ms{33.87}{4.57} & \msours{31.81}{5.68}{$-$2.06} \\
		SigLIP2-B & \ms{23.72}{2.15} & \msours{20.59}{2.16}{$-$3.13} & \ms{29.54}{3.15} & \msours{24.85}{2.95}{$-$4.69} \\
		CLIP RN50 & \ms{17.70}{0.87} & \msours{14.48}{2.51}{$-$3.22} & \ms{19.90}{0.83} & \msours{16.90}{2.34}{$-$3.00} \\
		\bottomrule
	\end{tabular}
\end{table}

\subsubsection{Crowd counting}
On DroneRGBT, the task head is a $1\times1$ density predictor for plain encoders. For
hierarchical encoders, it aligns the last three stages and fuses them through two
depthwise-separable blocks. Tab.~\ref{tab:count_main} shows that AnyVIA reduces MAE and RMSE for
all three encoders. CLIP RN50 has the largest MAE reduction (\textcolor{black}{$3.22$}) and SigLIP2-B the
largest RMSE reduction (\textcolor{black}{$4.69$}), while CLIP RN50 yields the lowest adapted errors (\textcolor{black}{$14.48$} MAE
and \textcolor{black}{$16.90$} RMSE).

\subsection{Comparison with generic feature upsampling}
\label{sec:naf_comparison}

\begin{table}[H]
\centering
\captionsetup{skip=3pt}
\caption{\textbf{\textcolor{black}{Generic feature upsampling on eight benchmarks.}}}
\label{tab:upsampler_main}
\label{tab:naf_pretraining}
\setlength{\tabcolsep}{2.3pt}
\renewcommand{\arraystretch}{1.03}
\footnotesize
\begin{tabular*}{\linewidth}{@{\extracolsep{\fill}}llccc>{\color{black}}c>{\color{black}}c>{\columncolor{anyviarow}}c@{}}
\toprule
Benchmark & Metric & Base & \makecell{NAF} & \makecell{AnyUp} & \makecell{NAF+$\mathcal{L}_{\mathrm{crop}}$} & \makecell{NAF+$\mathcal{L}_{\mathrm{mask}}$} & AnyVIA \\
\midrule
CART & mIoU$\uparrow$ & 57.22 & 61.10 & 60.76 & 61.15 & 59.91 & \textbf{61.43} \\
Kust4K & mIoU$\uparrow$ & 55.34 & 57.82 & 56.97 & 58.08 & 57.64 & \textbf{58.16} \\
UAV RGB-T 2400 & $S_\alpha\uparrow$ & 80.22 & 82.55 & 81.62 & \textbf{83.34} & 83.07 & 82.82 \\
VIAC & $S_\alpha\uparrow$ & 90.89 & 91.03 & 90.74 & \textbf{91.22} & 91.05 & 90.98 \\
DroneRGBT & MAE$\downarrow$ & 26.41 & 24.53 & 26.21 & 25.04 & 23.58 & \textbf{23.02} \\
KUSTDrone & mAP$\uparrow$ & 45.40 & 49.83 & 48.71 & 49.42 & 48.26 & \textbf{50.04} \\
UAV-CB & mAP$\uparrow$ & 27.38 & 29.38 & 28.07 & 31.73 & 28.13 & \textbf{32.55} \\
ATR-UMOD & mAP$\uparrow$ & 10.80 & 14.23 & 13.54 & 14.07 & 14.53 & \textbf{14.96} \\
\bottomrule
\end{tabular*}
\end{table}

Tab.~\ref{tab:upsampler_main} uses frozen DINOv2-B and adapters, matched task heads,
$2\times$ grids and $20$ downstream epochs. NAF \citep{chambon2026naf} and AnyUp
\citep{wimmer2026anyup} use official weights. Two NAF controls are pretrained on
UAVRGBT235K with crop consistency or Full's joint mask supervision and budget.
App.~\ref{app:naf_pretraining} details these controls and the cross-encoder comparison
(Fig.~\ref{fig:naf_comparison}).

AnyVIA outperforms NAF on seven of eight benchmarks and AnyUp on all eight.
Relative to both NAF controls pretrained on UAVRGBT235K, it achieves higher performance
on \textcolor{black}{six of eight benchmarks}. Under matched joint mask supervision and pretraining budgets, AnyVIA gains
\textcolor{black}{$4.42$ mAP points} on UAV-CB, \textcolor{black}{$1.78$ mAP points} on KUSTDrone,
and \textcolor{black}{$1.52$ mIoU points} on CART.

\subsection{Comparison with per-task VI adaptation}
\label{sec:comparison}
\begingroup
\setlength{\intextsep}{0pt}
\begin{wraptable}{r}{0.6\textwidth}
	\centering
	\captionsetup{justification=centering,singlelinecheck=false,
		aboveskip=0pt,belowskip=2pt}
	\caption{\textbf{Comparison with the encoder-specific adapter.}}
	\label{tab:compare_main}
	\setlength{\tabcolsep}{1.7pt}
	\renewcommand{\arraystretch}{1.08}
	\footnotesize
	\begin{tabular*}{\linewidth}{@{\extracolsep{\fill}}lcccc@{}}
	\toprule
	Method & \makecell[l]{Trainable\\adapter (M)} & \makecell[l]{CART\\mIoU$\uparrow$} &
	\makecell[c]{\textcolor{black}{Kust4K}\\mIoU$\uparrow$} & \makecell[c]{\textcolor{black}{KUSTDrone}\\ mAP$\uparrow$} \\
	\midrule
	Base & 0 & 57.22 & 55.34 & 45.40 \\
	UniRGB-IR & 8.90 & 58.81 & \textcolor{black}{57.55} & \textcolor{black}{47.46} \\
	\rowcolor{anyviarow}
	\textcolor{anyviaink}{AnyVIA} & 0 & \textbf{61.43} & \textbf{58.16} & \textbf{50.04} \\
	\bottomrule
\end{tabular*}
\end{wraptable}
\raggedright
With frozen DINOv2-B, UniRGB-IR \citep{yuan2025unirgb} trains $8.90$M adapter parameters
per task. We use its \textcolor{black}{official recipe with a $20$-epoch schedule} and matched task heads. We evaluate on CART, Kust4K, and KUSTDrone.

Tab.~\ref{tab:compare_main} shows that AnyVIA improves over UniRGB-IR by \textcolor{black}{$2.62$ and
$0.61$ mIoU} on CART and Kust4K, and \textcolor{black}{$2.58$ mAP} on KUSTDrone, while reusing the same frozen
$0.299$M adapter.
\par
\endgroup

\subsection{Transfer to domain-specific foundation models}
\label{sec:domain_vfms}
We evaluate VI-pretrained M-SpecGene \citep{zhou2025m}, IR-pretrained InfMAE
\citep{liu2024infmae} and mixed RGB--IR-pretrained UNIP \citep{zhang2025unip}.
AnyVIA improves all $12$ encoder--benchmark settings in Tab.~\ref{tab:domain_vfms}.
The largest gains occur on ATR-UMOD, reaching $3.80$, $3.83$ and $2.99$ mAP for
M-SpecGene, InfMAE and UNIP, respectively.

\begin{figure}[t]
	\centering
	\includegraphics[width=1.0\linewidth]{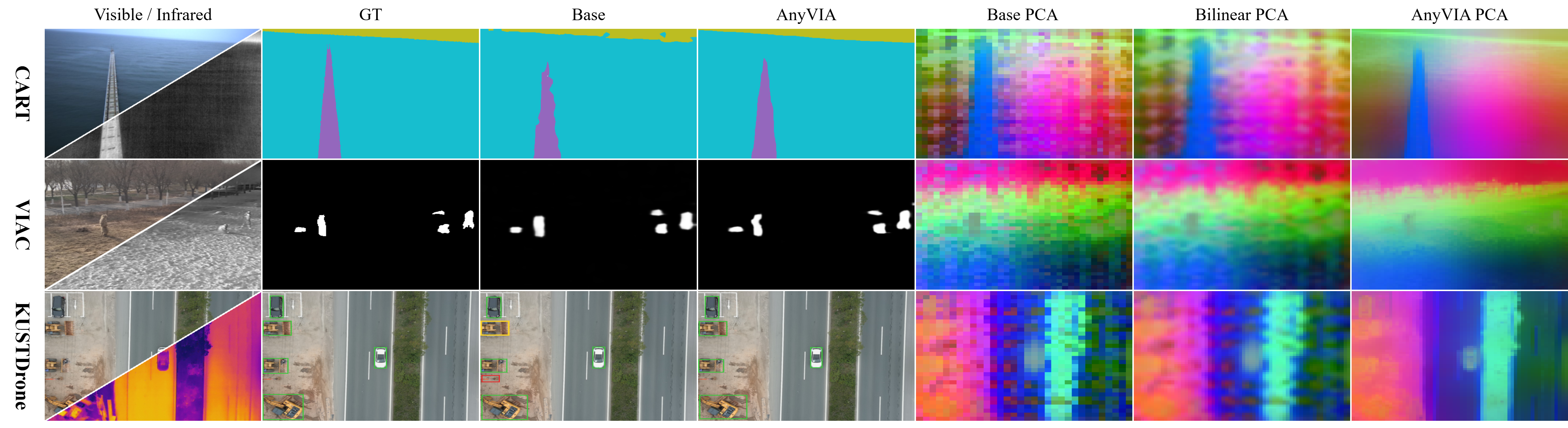}
	\caption{\textbf{Qualitative comparison.} Columns show the diagonally split visible and infrared pair, GT, the Base and AnyVIA predictions, followed by shared-basis PCA projections of the Base, bilinearly upsampled, and AnyVIA head inputs. KUSTDrone boxes mark GT and matched detections (green), false positives (red), and misses (yellow).}
	\label{fig:qualitative}
	\vspace{-10pt}
\end{figure}

\begin{table}[t]
	\centering
	\caption{\textbf{Transfer to VI- and infrared-pretrained foundation models.}}
	\label{tab:domain_vfms}
	\vspace{-7pt}
	\setlength{\tabcolsep}{2.6pt}
	\renewcommand{\arraystretch}{1.06}
	\footnotesize
	\newcommand{\domainours}[2]{\mbox{\textbf{#1}\,{\scriptsize\textcolor{anyviaink}{(#2)}}}}
	\begin{tabular}{@{}l l l >{\columncolor{anyviarow}}l l >{\columncolor{anyviarow}}l l >{\columncolor{anyviarow}}l@{}}
		\toprule
		\multirow{2}{*}{Benchmark} & \multirow{2}{*}{Metric} &
		\multicolumn{2}{c}{M-SpecGene (VI)} & \multicolumn{2}{c}{InfMAE (IR)} &
		\multicolumn{2}{c}{UNIP (IR)} \\
		\cmidrule(lr){3-4}\cmidrule(lr){5-6}\cmidrule(l){7-8}
		& & Base & \anyvialabel & Base & \anyvialabel & Base & \anyvialabel \\
		\midrule
		Kust4K & mIoU$\uparrow$ & 39.97 & \domainours{40.95}{+0.98} &
		13.03 & \domainours{13.46}{+0.43} & 41.85 & \domainours{43.25}{+1.40} \\
		UAV RGB-T 2400 & $S_\alpha\uparrow$ & 74.22 & \domainours{75.65}{+1.43} &
		60.16 & \domainours{61.30}{+1.14} & 73.99 & \domainours{76.51}{+2.52} \\
		KUSTDrone & mAP$\uparrow$ & 46.95 & \domainours{48.66}{+1.71} &
		37.92 & \domainours{41.30}{+3.38} & 46.73 & \domainours{48.00}{+1.27} \\
		ATR-UMOD & mAP$\uparrow$ & 8.70 & \domainours{12.50}{+3.80} &
		3.18 & \domainours{7.01}{+3.83} & 9.18 & \domainours{12.17}{+2.99} \\
		\bottomrule
	\end{tabular}
\end{table}

\subsection{Feature visualization}
\label{sec:qualitative}
Fig.~\ref{fig:qualitative} compares predictions and frozen DINOv2-B features using
shared-basis PCA projections. AnyVIA recovers sharper boundaries and more coherent
regions than bilinear interpolation on CART and VIAC. On KUSTDrone, it detects all
annotated objects, while Base adds one false positive and misses one object.

\Needspace{7\baselineskip}
\subsection{Ablation studies}
\label{sec:analysis}

We examine pretraining objectives, channel folding, fusion gains, input modalities
and inference cost. Initialization controls appear in App.~\ref{app:pretraining_controls}
(Tab.~\ref{tab:initialization_control}).

\Needspace{0.32\textheight}
\begingroup
\setlength{\intextsep}{0pt}
\begin{wraptable}{r}{0.44\textwidth}
	\centering
	\captionsetup{justification=centering,singlelinecheck=false,
		aboveskip=0pt,belowskip=2pt}
\caption{\textbf{Ablation study.}}
	\label{tab:ablation_main}
	\setlength{\tabcolsep}{1.7pt}
	\renewcommand{\arraystretch}{1.08}
	\footnotesize
	\begin{tabularx}{\linewidth}{@{}>{\raggedright\arraybackslash}Xcc@{}}
		\toprule
		Setting & \makecell[l]{CART\\mIoU$\uparrow$} & \makecell[c]{KUSTDrone\\mAP$\uparrow$} \\
		\midrule
		Base & \ms{57.43}{0.74} & \ms{45.47}{0.08} \\
		Bilinear $2\times$ & \ms{57.76}{0.64} & \ms{45.65}{0.04} \\
		\midrule
		w/o pretraining & \ms{55.65}{1.01} & \ms{36.76}{0.49} \\
		w/o $\mathcal{L}_{\mathrm{mask}}$ & \ms{60.41}{0.67} & \ms{49.59}{0.37} \\
		w/o $\mathcal{L}_{\mathrm{crop}}$ & \ms{59.79}{0.98} & \ms{47.10}{0.36} \\
		Separate supervision & \ms{60.37}{0.81} & \ms{48.97}{0.24} \\
		\midrule
		w/o $g_n$ & \ms{61.38}{0.34} & \ms{49.84}{0.14} \\
		\midrule
		\rowcolor{anyviarow}
		\textcolor{anyviaink}{Full AnyVIA} & \textcolor{black}{\ms{61.92}{0.74}} & \textcolor{black}{\ms{50.39}{0.32}} \\
		\bottomrule
	\end{tabularx}
\end{wraptable}
Tab.~\ref{tab:ablation_main} ablates AnyVIA on DINOv2-B under the protocol of
Sec.~\ref{sec:exp_setup}. \emph{Base} feeds the frozen encoder features to the task head.

\smallskip\noindent\textbf{Pretraining objectives.} \emph{w/o pretraining} freezes both RGEs
at random initialization and falls below Base. Removing $\mathcal{L}_{\mathrm{crop}}$ loses
\textcolor{black}{$2.13$ and $3.29$} points on CART and KUSTDrone, respectively.
Removing joint mask supervision loses \textcolor{black}{$1.51$ and $0.80$}, while
supervising each decoded stream separately loses \textcolor{black}{$1.55$ and $1.43$}.
These paired gains provide a \textcolor{black}{positive downstream signal for joint supervision},
with larger drops from removing crop consistency. Feature-direction and
joint-supervision diagnostics appear in Apps.~\ref{app:crop_consistency} and
\ref{app:pretraining_controls}.

\smallskip\noindent\textbf{Channel folding.} The \emph{w/o $g_n$} variant retains the same Q/K configuration but splits native-width values across four heads, changing the channel-to-head assignment (App.~\ref{app:cross_attention}). It loses \textcolor{black}{$0.54$} mIoU points on CART and \textcolor{black}{$0.55$} mAP points on KUSTDrone relative to Full AnyVIA. 
\par
\WFclear
\endgroup

\textbf{Learned guidance versus interpolation.} Bilinear $2\times$ gains \textcolor{black}{$0.33/0.18$}
points over Base on CART/KUSTDrone; AnyVIA exceeds it by \textcolor{black}{$4.16/4.75$} points
(Tab.~\ref{tab:ablation_main}). App.~\ref{app:bilinear} extends this comparison to SOD
and detection.

\smallskip\noindent\textbf{Downstream fusion gain.}
Tab.~\ref{tab:joint_separate_single} compares Joint ($J$) and Separate ($S$) on all
eight held-out benchmarks with frozen DINOv2-B and adapters. Let Best denote each
scheme's stronger single modality. We define $G=\mathrm{Both}-\mathrm{Best}$, reversing
the sign for MAE, and $\Delta G=G_J-G_S$.
\textcolor{black}{Joint yields a larger fusion gain on seven of eight benchmarks}, supporting
downstream fusion benefits beyond gains in individual modalities.

\begin{table}[t]
	\centering
	\captionsetup{skip=3pt}
	\caption{\textbf{Downstream fusion gains under joint and separate supervision.}
	Downstream scores with visible (Vis.), infrared (IR) and bimodal (Both) inputs.}
	\label{tab:joint_separate_single}
	\setlength{\tabcolsep}{2pt}
	\renewcommand{\arraystretch}{1.08}
	\footnotesize
	\begin{tabular*}{\linewidth}{@{\extracolsep{\fill}}l*{8}{r}>{\color{black}}r@{}}
	\toprule
	\multirow{2}{*}{Benchmark} & \multicolumn{4}{c}{Joint} & \multicolumn{4}{c}{Separate supervision} & \multirow{2}{*}{$\boldsymbol{\Delta G}$} \\
	\cmidrule(lr){2-5}\cmidrule(lr){6-9}
	 & Vis. & IR & Both & $G_J$ & Vis. & IR & Both & $G_S$ & \\
	\midrule
	CART (mIoU$\uparrow$) & 59.24 & 54.15 & 61.43 & $+2.19$ & 58.61 & 53.74 & 60.93 & $+2.32$ & $\boldsymbol{-0.13}$ \\
	Kust4K (mIoU$\uparrow$) & 48.03 & 43.23 & 58.16 & $+10.13$ & 47.36 & 42.52 & 56.88 & $+9.52$ & $\boldsymbol{+0.61}$ \\
	KUSTDrone (mAP$\uparrow$) & 47.77 & 37.06 & 50.04 & $+2.27$ & 47.25 & 36.46 & 49.23 & $+1.98$ & $\boldsymbol{+0.29}$ \\
	ATR-UMOD (mAP$\uparrow$) & 13.82 & 11.71 & 14.96 & $+1.14$ & 13.48 & 11.37 & 14.24 & $+0.76$ & $\boldsymbol{+0.38}$ \\
	UAV-CB (mAP$\uparrow$) & 27.47 & 33.04 & 32.55 & $-0.49$ & 26.19 & 32.57 & 31.16 & $-1.41$ & $\boldsymbol{+0.92}$ \\
	UAV RGB-T 2400 ($S_\alpha\uparrow$) & 61.44 & 80.83 & 82.82 & $+1.99$ & 60.56 & 80.65 & 82.07 & $+1.42$ & $\boldsymbol{+0.57}$ \\
	VIAC ($S_\alpha\uparrow$) & 90.67 & 83.27 & 90.98 & $+0.31$ & 90.46 & 82.94 & 90.73 & $+0.27$ & $\boldsymbol{+0.04}$ \\
	DroneRGBT (MAE$\downarrow$) & 48.52 & 32.13 & 23.02 & $+9.11$ & 49.67 & 33.41 & 24.83 & $+8.58$ & $\boldsymbol{+0.53}$ \\
	\bottomrule
	\end{tabular*}
\end{table}

\textbf{Input modalities.} Across four benchmarks, AnyVIA improves all $12$ paired-input
and $17/24$ single-modality settings for DINOv2-B, M-SpecGene and CLIP RN50
(Tab.~\ref{tab:modality_full}).

\smallskip\noindent\textbf{Inference cost and output scale.} Tab.~\ref{tab:cost_scale_main}
reports complete-model costs. \textcolor{black}{Guidance is computed once per modality and shared
across channel groups}; $f=2$ adds \textcolor{black}{$6.9$--$11.7\%$} FLOPs over Base. Output-scale
and upsampler-efficiency comparisons appear in Apps.~\ref{app:transformation_upsampling}
and \ref{app:efficiency}.

\begin{table}[H]
\centering
\captionsetup{skip=3pt}
\caption{\textbf{\textcolor{black}{End-to-end inference efficiency across downstream tasks.}} All results use a frozen DINOv2-B on an RTX 4090 GPU with batch size 1. MiB denotes peak allocated memory.}
\label{tab:cost_scale_main}
\setlength{\tabcolsep}{2.2pt}
\renewcommand{\arraystretch}{1.03}
\footnotesize
\begin{tabular*}{\linewidth}{@{\extracolsep{\fill}}ll*{9}{r}@{}}
\toprule
& & \multicolumn{3}{c}{Base} & \multicolumn{3}{c}{\textcolor{black}{AnyVIA $f=1$}} & \multicolumn{3}{c}{\textcolor{black}{AnyVIA $f=2$}} \\
\cmidrule(lr){3-5}\cmidrule(lr){6-8}\cmidrule(l){9-11}
Dataset & Input & GFLOPs & ms & MiB & GFLOPs & ms & MiB & GFLOPs & ms & MiB \\
\midrule
CART & $512\times512$ & 606.3 & 31.6 & 548.7 & 620.0 & 33.7 & 549.8 & 661.0 & 40.6 & 651.5 \\
Kust4K & $512\times512$ & 606.3 & 31.7 & 548.7 & 620.0 & 33.7 & 549.8 & 661.0 & 40.6 & 651.5 \\
UAV RGB-T 2400 / VIAC & $512\times512$ & 606.5 & 31.9 & 548.9 & 620.1 & 33.9 & 550.0 & 661.6 & 40.8 & 651.7 \\
DroneRGBT & $512\times640$ & 795.5 & 48.3 & 650.5 & 809.3 & 50.3 & 651.7 & 850.7 & 57.5 & 657.4 \\
KUSTDrone & $448\times448$ & 434.1 & 45.1 & 539.8 & 444.3 & 49.4 & 541.0 & 485.0 & 50.5 & 641.4 \\
UAV-CB & $448\times448$ & 434.1 & 44.1 & 539.8 & 444.3 & 48.6 & 540.9 & 485.0 & 50.1 & 641.3 \\
ATR-UMOD & $448\times448$ & 434.3 & 46.8 & 540.4 & 444.5 & 52.4 & 541.6 & 485.2 & 55.9 & 642.0 \\
\bottomrule
\end{tabular*}
\end{table}

\section{Conclusion}
AnyVIA is an encoder-agnostic VI adapter pretrained once on UAVRGBT235K and reused in frozen
form across vision encoders and aerial tasks. Raw-image guidance and projection-free values decouple its learned
parameters from the host feature width. Shared-prompt supervision coordinates the two
modalities, while directional consistency aligns refined and host feature directions. Across eight
held-out UAV benchmarks and five tasks, AnyVIA improves diverse pretrained encoders.

\clearpage

\appendix
\renewcommand{\anyvialabel}{+AnyVIA}
\raggedbottom
\section{UAVRGBT235K in Detail}
\label{app:dataset}
\begin{figure}[H]
\centering
\includegraphics[width=\linewidth]{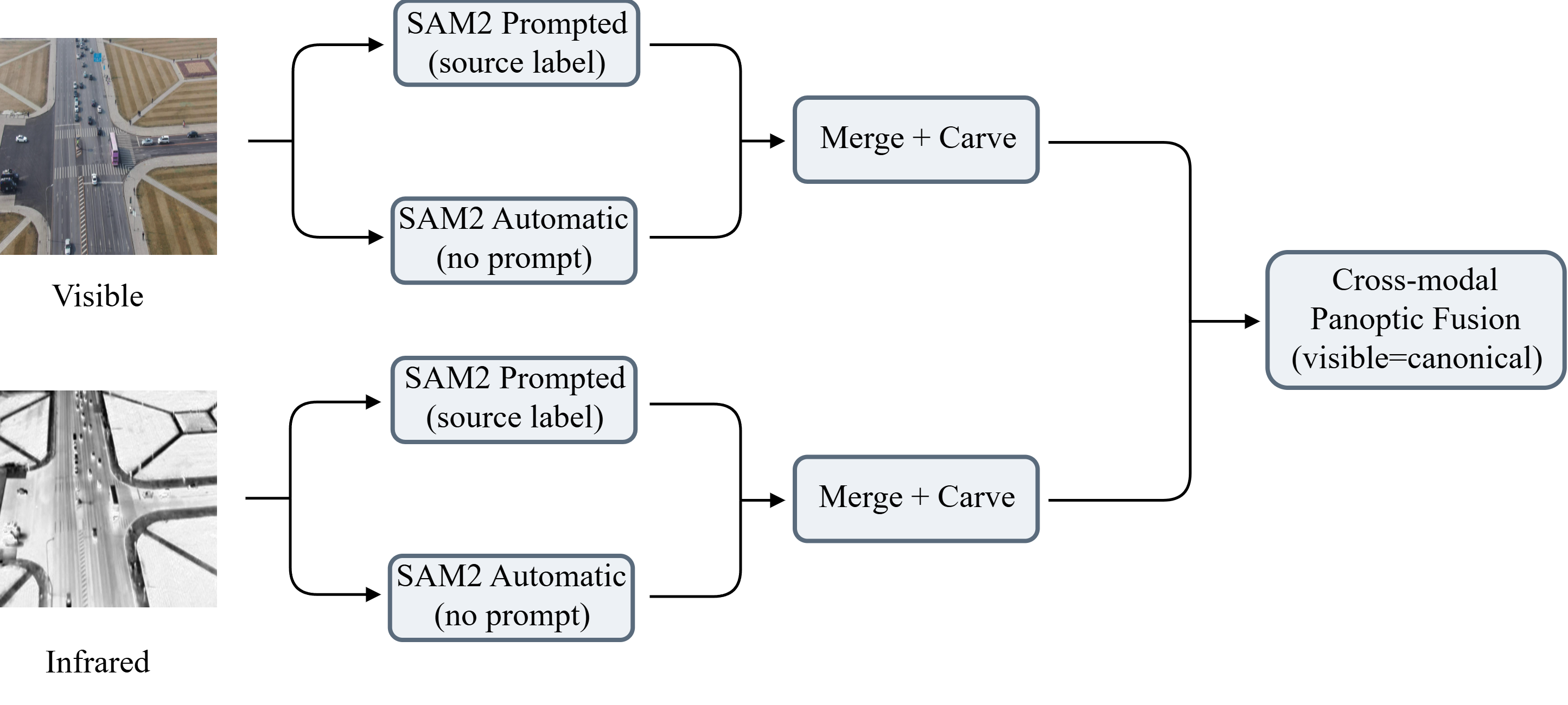}
\caption{\textbf{UAVRGBT235K annotation pipeline.} A frozen SAM2
\citep{ravi2024sam2} processes the visible and infrared images independently through
two complementary branches. The prompted branch converts source labels into instance
masks, whereas the automatic branch recovers objects absent from the source annotations.
Within each modality, the two mask sets are merged and carved into a panoptic layer.
The visible and infrared layers are then fused in the visible coordinate frame to produce
cross-modal object-level supervision for AnyVIA pretraining.}
\label{fig:dataset}
\end{figure}

Tab.~\ref{tab:dataset} lists the ten sources and their contribution, and
Fig.~\ref{fig:dataset} shows the annotation pipeline summarized in Sec.~\ref{sec:data}.
Eight detection sources contribute $105{,}175$ pairs and two tracking sources the remaining
$12{,}493$. The prompted branch converts each source box or oriented box into an instance
mask. The automatic branch supplies additional unprompted object masks. Their merged outputs
yield $60.8$ masks per pair.

\begin{table}[H]
\centering
\caption{\textbf{UAVRGBT235K composition.} Ten aerial visible--infrared sources are
	standardized into paired, modality-wise panoptic masks. \emph{None} of the eight datasets
	used for downstream evaluation is included. All downstream results
	in this paper are out-of-domain with respect to adapter pretraining.}
\label{tab:dataset}
\setlength{\tabcolsep}{5pt}\small
\begin{tabular}{llrrr}
\toprule
Source & Task & Pairs & Masks & Masks/pair \\
\midrule
RGBT-Tiny \citep{ying2025visible}          & detection & 34{,}015 & 1{,}414{,}137 & 41.6 \\
DroneVehicle \citep{sun2022drone}          & detection & 28{,}437 & 1{,}692{,}321 & 59.5 \\
RTDOD \citep{feng2023rtdod}                & detection & 16{,}176 & 1{,}119{,}656 & 69.2 \\
ESCVehicle \citep{song2026escvehicle}      & detection & 10{,}727 &   733{,}995 & 68.4 \\
VTUAV \citep{zhang2022visible}             & tracking  &  7{,}057 &   476{,}380 & 67.5 \\
RGBTDronePerson \citep{zhang2023drone}     & detection &  6{,}125 &   534{,}130 & 87.2 \\
HiAI \citep{xiao2025benchmark}             & tracking  &  5{,}436 &   859{,}157 & 158.0 \\
VTSaR \citep{zhang2025aerial}              & detection &  5{,}324 &   170{,}277 & 32.0 \\
NII-CU \citep{speth2022deep}               & detection &  3{,}126 &    80{,}482 & 25.7 \\
VEDAI \citep{razakarivony2016vehicle}      & detection &  1{,}245 &    73{,}981 & 59.4 \\
\midrule
\textbf{UAVRGBT235K} & & \textbf{117{,}668} & \textbf{7{,}154{,}516} & \textbf{60.8} \\
\bottomrule
\end{tabular}
\end{table}

\section{AnyVIA Implementation Details}
\label{app:anyvia}

\subsection{Raw Guidance Encoder}
Each RGE uses a $3\times3$ stem convolution to project the three-channel guidance image to
$D=128$ channels. The detail branch applies GroupNorm, SiLU, a depthwise $3\times3$
convolution, SiLU, and a $1\times1$ pointwise projection to produce $D/2$ channels. The
context branch first applies a $1\times1$ GSC projection to $D/2$ channels, followed by three
$3\times3$ GSC blocks. The initial projection and the three cascade outputs are concatenated
and reduced from $2D$ to $D/2$ channels by a $1\times1$ CGS block. Concatenating the detail
and context outputs restores the channel width to $D$. Adaptive average pooling maps the
result to the guidance resolution, after which 2D rotary positional encoding
\citep{heo2024ropevit} encodes spatial position.

\subsection{Cross-attention configuration}
\label{app:cross_attention}
The guidance $G_m$ has $D=128$ channels, split into \textcolor{black}{four heads of 32 channels} that serve as
both queries and keys. Queries lie on the $2h\times2w$ grid. Keys are average pooled to the
$h\times w$ host grid and aligned to the query grid by nearest-neighbor upsampling, and each
query attends to a $9\times9$ neighborhood with dilation $f$. The values are the folded host
features, \textcolor{black}{with 32 value channels per head in each group}, so host channel $c$ is aggregated by head $\lfloor (c \bmod D)/(D/4)\rfloor$.
\textcolor{black}{All $n$ groups share $G_m$, and the cross-attention has no learnable parameters.}

The \emph{w/o $g_n$} variant retains the same Q/K, four heads, neighborhood, RoPE, and output scale, but splits the native $C$ value channels into four blocks of $C/4$ channels. Channel $c$ uses head $\lfloor c/(C/4)\rfloor$, rather than the within-group assignment above. The unfolded implementation requires $C$ to be divisible by four.

\subsection{Training settings}
We pretrain AnyVIA for $10$ epochs using AdamW with an initial learning rate of $2\times10^{-4}$, cosine decay to $2\times10^{-5}$, and weight decay of $10^{-5}$. Training uses a global batch of \textcolor{black}{$32$ visible--infrared pairs ($64$ images)}, totaling $36{,}770$ optimizer updates over $10$ epochs. The host encoder receives $512\times512$ images. We sample up to three instance masks per image pair and derive a shared box prompt for the two modality branches from each mask. The focal, Dice, IoU, and object-score terms in the SAM2 objective are weighted by $20$, $1$, $1$, and $1$, respectively. Mask logits are summed before mask supervision, whereas the auxiliary IoU and object-score predictions are averaged across modalities. Pretraining updates the two RGEs. The Hiera-B$+$ trunk, FPN neck, prompt encoder, and mask decoder remain frozen.

\subsection{Feature and crop alignment}
For each modality, AnyVIA refines the stride-$16$ Hiera-B$+$ trunk feature map ($C=448$)
from $32\times32$ to $64\times64$. Directional consistency is evaluated at the refined
resolution. For mask supervision, the refined features are average-pooled to $32\times32$
before entering the frozen FPN neck and mask decoder. Preprocessing retains
$I_m^{\mathrm{hr}}$ at $1024\times1024$ and forms the $512\times512$ encoder input $I_m$.
A $256\times256$ reference crop from $I_m^{\mathrm{hr}}$ is encoded at its native resolution to produce a $16\times16$ feature map. The corresponding window in the refined
$64\times64$ map also has a resolution of $16\times16$, covering the same image region at
the same spatial sampling density. Crop coordinates are selected from the aggregate
foreground mask, constrained to the image boundaries, and shared across modalities.

\begin{table}[!htbp]
\centering
\newcommand{\scpos}[1]{\textbf{#1}}
\newcommand{\scneg}[1]{#1}
\caption{\textbf{Transfer across DINOv2 encoder scales.} Results are reported on \textcolor{black}{all eight
benchmarks}.}
\label{tab:encoder_scale}
\setlength{\tabcolsep}{3pt}
\renewcommand{\arraystretch}{1.06}
\footnotesize
\begin{tabular*}{\linewidth}{@{\extracolsep{\fill}}lllllllll@{}}
\toprule
Encoder & CART & Kust4K & UAV RGB-T & \textcolor{black}{VIAC} & KUSTDrone & \textcolor{black}{UAV-CB} & ATR-UMOD & \textcolor{black}{DroneRGBT} \\
 & mIoU$\uparrow$ & mIoU$\uparrow$ & 2400 $S_\alpha\uparrow$ & $S_\alpha\uparrow$ &
mAP$\uparrow$ & mAP$\uparrow$ & mAP$\uparrow$ & MAE$\downarrow$ \\
\midrule
DINOv2-S & 54.16 & 51.47 & 78.89 & 90.39 & 44.40 & 26.36 & 8.72 & 18.58 \\
\rowcolor{anyviarow}
\quad+AnyVIA & \scpos{55.77} & \scpos{53.52} & \scpos{81.13} & \scneg{89.98} &
 \scpos{48.27} & \scpos{28.83} & \scpos{12.88} & \scneg{25.04} \\
\addlinespace[1pt]
DINOv2-B & 57.22 & 55.34 & 80.22 & 90.89 & 45.40 & 27.38 & 10.80 & 26.41 \\
\rowcolor{anyviarow}
\quad+AnyVIA & \scpos{61.43} & \scpos{58.16} & \scpos{82.82} & \scpos{90.98} &
 \scpos{50.04} & \scpos{32.55} & \scpos{14.96} & \scpos{23.02} \\
\addlinespace[1pt]
DINOv2-L & 61.26 & 57.30 & 80.60 & 90.87 & 51.37 & 36.50 & 14.14 & 22.02 \\
\rowcolor{anyviarow}
\quad+AnyVIA & \scpos{63.37} & \scpos{60.08} & \scpos{83.11} & \scneg{90.66} &
 \scpos{52.03} & \scneg{33.44} & \scpos{16.71} & \scneg{24.78} \\
\bottomrule
\end{tabular*}
\end{table}

\section{Additional Analyses}
\label{app:additional_analyses}
\subsection{Transfer across encoder scales}
\label{app:encoder_scale}
We evaluate AnyVIA with DINOv2-S, -B, and -L on all eight benchmarks
(Tab.~\ref{tab:encoder_scale}). None of these encoders is seen during pretraining, and the
same frozen adapter is applied to host widths from $384$ to $1024$. AnyVIA improves all three
scales on CART, Kust4K, UAV RGB-T 2400, KUSTDrone, and ATR-UMOD, and improves all eight
benchmarks with DINOv2-B. On CART, Kust4K, and UAV RGB-T 2400, scaling from DINOv2-S to DINOv2-L increases Base performance by $1.71$--$7.10$ points. AnyVIA further improves the corresponding Base results by $1.61$, $2.05$, and $2.24$ points for DINOv2-S and by $2.11$, $2.78$, and $2.51$ points for DINOv2-L, respectively. \textcolor{black}{Overall, AnyVIA improves $19$ of
the $24$ encoder--benchmark settings.}

\subsection{Effect of pretraining data scale}
\label{app:pretraining_scale}
\begin{figure}[H]
	\centering
	\includegraphics[width=\linewidth]{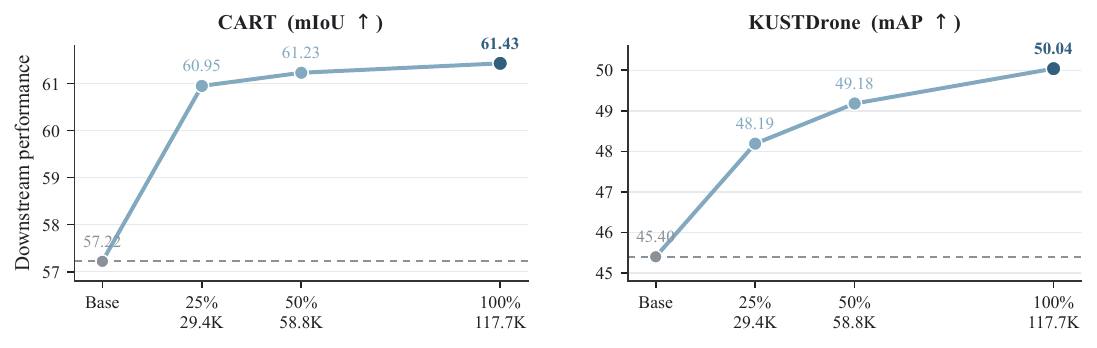}
	\caption{\textbf{Effect of pretraining data scale.} Downstream performance with DINOv2-B after pretraining AnyVIA on $29{,}417$--$117{,}668$ image pairs.}
	\label{fig:pretraining_scale}
\end{figure}

We pretrain AnyVIA on $25\%$, $50\%$, and $100\%$ of UAVRGBT235K and evaluate each frozen
adapter with DINOv2-B under the downstream protocols used in the main experiments.
Performance increases with the amount of pretraining data on both CART and KUSTDrone
(Fig.~\ref{fig:pretraining_scale}). At $25\%$ of the data, AnyVIA retains $89\%$ and $60\%$
of its full-data gains on CART and KUSTDrone, respectively. These ratios increase to $95\%$
and $81\%$ with $50\%$ of the data. Performance rises monotonically through the full-data
setting on both benchmarks.

\begin{table}[!htbp]
\centering
\caption{\textbf{Comparison with bilinear $2\times$ upsampling.} Base uses the original
feature resolution, while bilinear upsampling and AnyVIA produce features at the same
$2\times$ resolution. SOD is evaluated by $S_\alpha\uparrow$ and
detection by mAP$\uparrow$. $\Delta$ denotes the improvement of AnyVIA over bilinear upsampling.}
\label{tab:bilinear_main}
\setlength{\tabcolsep}{4.2pt}
\renewcommand{\arraystretch}{1.03}
\footnotesize
\begin{tabular}{@{}llrr>{\columncolor{anyviarow}}rr@{}}
\toprule
Benchmark & Encoder & Base $1\times$ & Bilinear $2\times$ & AnyVIA $2\times$ & $\Delta\uparrow$ vs. bilinear \\
\midrule
\multicolumn{6}{@{}l}{\textit{Salient object detection ($S_\alpha\uparrow$)}} \\
UAV RGB-T 2400 & DINOv2-B   & 80.22 & 80.64 & \textcolor{black}{\textbf{82.82}} & \textcolor{black}{+2.18} \\
               & M-SpecGene & 74.22 & 75.02 & \textcolor{black}{\textbf{75.65}} & \textcolor{black}{+0.63} \\
\addlinespace[2pt]
\multicolumn{6}{@{}l}{\textit{Horizontal object detection (mAP$\uparrow$)}} \\
\multirow{4}{*}{KUSTDrone}
 & DINOv2-B   & \textcolor{black}{45.40} & \textcolor{black}{45.65} & \textcolor{black}{\textbf{50.04}} & \textcolor{black}{+4.39} \\
 & CLIP ViT-B & 26.42 & 26.47 & \textbf{39.14} & +12.67 \\
 & Swin-B     & 28.93 & 29.52 & \textbf{33.21} & +3.69 \\
 & CLIP RN50  & 34.05 & 34.97 & \textbf{36.17} & +1.20 \\
\addlinespace[1pt]
\multirow{4}{*}{UAV-CB}
 & DINOv2-B   & 27.38 & 28.14 & \textbf{32.55} & +4.41 \\
 & CLIP ViT-B & 7.26  & 8.05  & \textbf{24.17} & +16.12 \\
 & Swin-B     & 9.01  & 9.60  & \textbf{12.54} & +2.94 \\
 & CLIP RN50  & 15.63 & 16.19 & \textbf{16.50} & +0.31 \\
\addlinespace[2pt]
\multicolumn{6}{@{}l}{\textit{Oriented object detection (mAP$\uparrow$)}} \\
\multirow{4}{*}{ATR-UMOD}
 & DINOv2-B   & 10.80 & 13.14 & \textbf{14.96} & +1.82 \\
 & CLIP ViT-B & 0.93  & 0.85  & \textbf{4.25}  & +3.40 \\
 & Swin-B     & 1.45  & 1.62  & \textbf{2.70}  & +1.08 \\
 & CLIP RN50  & 1.95  & 2.53  & \textbf{3.77}  & +1.24 \\
\bottomrule
\end{tabular}
\end{table}

\subsection{Bilinear interpolation control}
\label{app:bilinear}
We compare AnyVIA with parameter-free bilinear $2\times$ upsampling in matched control runs.
Base, bilinear upsampling, and AnyVIA use the same frozen encoder, task-head architecture,
and training protocol. As shown in Tab.~\ref{tab:bilinear_main}, AnyVIA outperforms bilinear
upsampling in all 14 settings, with gains ranging from $0.31$ to $16.12$ points. The largest
margin occurs with CLIP ViT-B on UAV-CB, and the smallest with CLIP RN50 on UAV-CB.

\subsection{Feature-direction consistency}
\label{app:crop_consistency}
\begin{figure}[t]
	\centering
	\includegraphics[width=\linewidth]{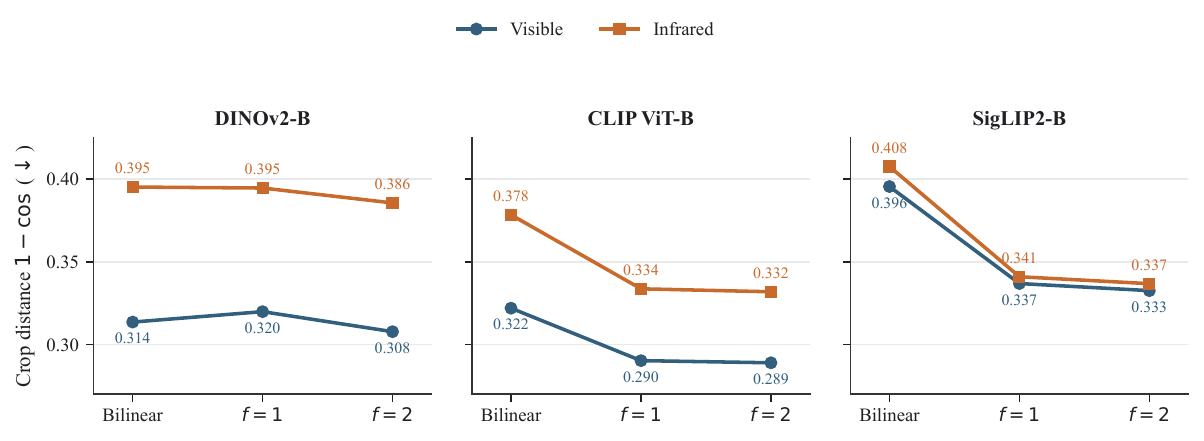}
	\caption{\textbf{Feature-direction consistency on the CART validation set.} Curves show the mean $1-\cos$ distance between refined crop features and frozen host features extracted from the corresponding higher-resolution crops. Results are reported separately for visible and infrared inputs. Lower values indicate stronger consistency.}
	\label{fig:crop_consistency}
\end{figure}

We evaluate feature-direction consistency on the CART validation set for three unseen encoders
using the distance in Eq.~\ref{eq:crop}. Fig.~\ref{fig:crop_consistency} compares bilinear $2\times$
upsampling with AnyVIA at factors $f=1$ and $f=2$. The full $f=2$ model produces the lowest
distance for both modalities with every encoder. Averaged over modalities, it reduces the
distance from bilinear interpolation by $0.0077$, $0.0397$, and $0.0669$ for DINOv2-B,
CLIP ViT-B, and SigLIP2-B, respectively. Across the paired comparisons, $f=2$ yields a
lower distance than bilinear interpolation in $93.3\%$ of cases and than $f=1$ in $92.3\%$.

\subsection{Feature transformation and spatial upsampling}
\label{app:transformation_upsampling}
\begin{figure}[H]
	\centering
	\includegraphics[width=\linewidth]{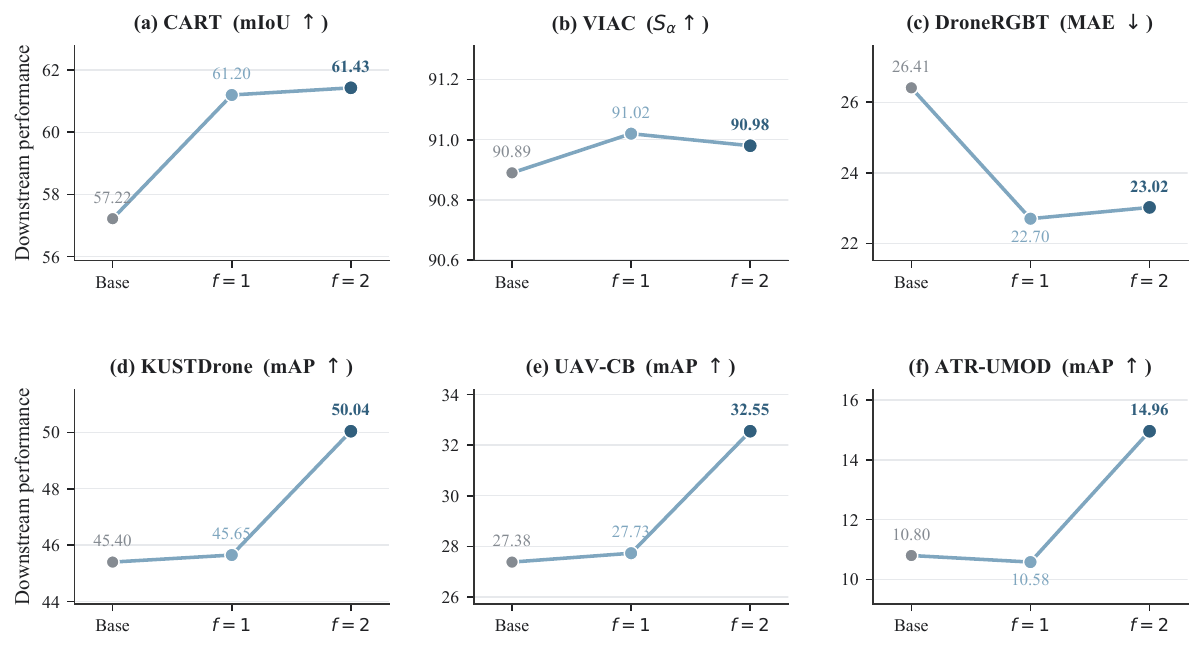}
	\caption{\textbf{Feature transformation and spatial upsampling.} Frozen DINOv2-B with Base and AnyVIA at the original ($f=1$) and $2\times$ ($f=2$) output resolutions. Higher is better except for DroneRGBT MAE.}
	\label{fig:transformation_upsampling}
\end{figure}

We compare Base with AnyVIA features evaluated at the original output resolution ($f=1$)
and at $2\times$ resolution ($f=2$). Fig.~\ref{fig:transformation_upsampling}(a)--(c)
shows that at $f=1$, AnyVIA improves over Base by $3.98$ mIoU points on CART and
$0.13$ $S_\alpha$ points on VIAC, and reduces MAE by $3.71$ on DroneRGBT.
Compared with $f=2$, the $f=1$ result is $0.23$ mIoU points lower on CART,
$0.04$ $S_\alpha$ points higher on VIAC, and $0.32$ lower in MAE on DroneRGBT.

As shown in Fig.~\ref{fig:transformation_upsampling}(d)--(f), AnyVIA at $f=1$
differs from Base by \textcolor{black}{$+0.25$, $+0.35$ and $-0.22$} mAP points on KUSTDrone,
UAV-CB and ATR-UMOD, respectively. Increasing the output resolution from $f=1$
to $f=2$ improves mAP by \textcolor{black}{$4.39$, $4.82$ and $4.38$ points}.
The higher output resolution improves all three detection benchmarks and CART,
\textcolor{black}{whereas VIAC and DroneRGBT favor $f=1$, indicating that its benefits are task-dependent.}
Sec.~\ref{sec:analysis} compares complete-model inference costs at both output scales
in Tab.~\ref{tab:cost_scale_main}.

\subsection{Input modality analysis}
\label{app:ablations}
We evaluate Base and AnyVIA with visible-only, infrared-only, and paired inputs for three
encoders across four benchmarks. For UAV-CB, each single-modality setting uses the
annotations associated with that modality. As shown in Tab.~\ref{tab:modality_full}, AnyVIA
improves all 12 paired-input settings and 17 of the 24 single-modality settings. The
paired-input gains range from $0.87$ to $5.17$ points across the evaluated encoders and
benchmarks.

\begin{table}[H]
\centering
\caption{\textbf{Input modality analysis across four benchmarks.} Base and AnyVIA are
evaluated with visible-only, infrared-only, and paired inputs using DINOv2-B, M-SpecGene,
and CLIP RN50. Each cell reports Base/AnyVIA.}
\label{tab:modality_full}
\begin{tabular}{@{}llrrrr@{}}
\toprule
Encoder & Input & \makecell{CART\\mIoU$\uparrow$} & \makecell{Kust4K\\mIoU$\uparrow$} &
\makecell{KUSTDrone\\mAP$\uparrow$} & \makecell{UAV-CB\\mAP$\uparrow$} \\
\midrule
\multirow{3}{*}{DINOv2-B}
 & Visible  & \baseours{55.77}{59.24} & \textbf{48.10}/48.03 & \baseours{43.90}{47.77} & \baseours{26.59}{27.47} \\
 & Infrared & \baseours{52.24}{54.15} & \baseours{43.17}{43.23} & \baseours{35.07}{37.06} & \textbf{33.20}/33.04 \\
 & Paired   & \baseours{57.22}{61.43} & \baseours{55.34}{58.16} & \baseours{45.40}{50.04} & \baseours{27.38}{32.55} \\
\addlinespace[1pt]
\multirow{3}{*}{M-SpecGene}
 & Visible  & \baseours{35.46}{35.62} & \textbf{34.65}/33.54 & \textbf{46.45}/46.31 & \textbf{24.03}/21.83 \\
 & Infrared & \baseours{26.58}{26.90} & \textbf{27.79}/26.60 & \baseours{36.52}{36.88} & \baseours{36.49}{38.15} \\
 & Paired   & \baseours{37.34}{38.47} & \baseours{39.97}{40.95} & \baseours{46.95}{48.66} & \baseours{28.10}{31.13} \\
\addlinespace[1pt]
\multirow{3}{*}{CLIP RN50}
 & Visible  & \baseours{32.94}{35.04} & \baseours{34.75}{35.86} & \baseours{31.95}{33.10} & \textbf{12.67}/10.03 \\
 & Infrared & \baseours{23.30}{25.44} & \baseours{26.92}{27.18} & \baseours{25.53}{27.67} & \baseours{17.09}{18.22} \\
 & Paired   & \baseours{31.39}{34.30} & \baseours{35.88}{38.74} & \baseours{34.05}{36.17} & \baseours{15.63}{16.50} \\
\bottomrule
\end{tabular}
\end{table}

\subsection{Guidance source}
\label{app:guidance}
AnyVIA derives $Q$ and $K$ from the input image. A matched variant derives them from the folded
host features. This variant reaches $60.22$ on CART and $42.06$ on KUSTDrone with $0.59$M
adapter parameters, compared with $61.43$, $50.04$, and $0.299$M for AnyVIA
(Tab.~\ref{tab:guidance}).

\begin{table}[H]
	\centering
	\captionsetup{skip=2pt}
	\caption{\textbf{Guidance source.} Performance and adapter size when $Q$ and $K$ are derived from the input image or folded host features.}
	\label{tab:guidance}
	\begin{tabular}{@{}lrrr@{}}
		\toprule
		$Q$ and $K$ derived from & Adapter params $\downarrow$ & \makecell{CART\\mIoU$\uparrow$} & \makecell{KUSTDrone\\mAP$\uparrow$} \\
		\midrule
		Input image (AnyVIA) & $0.299$M & \textbf{61.43} & \textbf{50.04} \\
		Folded host features & $0.59$M & 60.22 & 42.06 \\
		\bottomrule
	\end{tabular}
\end{table}

\subsection{Computational efficiency}
\label{app:efficiency}
Tab.~\ref{tab:efficiency_methods} extends the complete-model inference-cost comparison in
Tab.~\ref{tab:cost_scale_main} with bilinear $2\times$ upsampling, NAF and AnyUp.
Tab.~\ref{tab:efficiency} compares encoder scales on CART. SOD and COD share input and head architectures.

\begin{table}[H]
\centering
\captionsetup{skip=3pt}
\caption{\textbf{\textcolor{black}{Full-model efficiency across encoder scales on CART.}} Paired $512\times512$ inputs and the same segmentation-head architecture. Parameters count the adapter only.}
\label{tab:efficiency}
\setlength{\tabcolsep}{4pt}
\renewcommand{\arraystretch}{1.0}
\footnotesize
\begin{tabular*}{\linewidth}{@{\extracolsep{\fill}}ll lrrrr@{}}
\toprule
Encoder & $C$ & Setting & \makecell{Adapter\\params (M)$\downarrow$} & GFLOPs$\downarrow$ & \makecell{Latency\\(ms)$\downarrow$} & \makecell{Peak memory\\(MiB)$\downarrow$} \\
\midrule
\multirow{6}{*}{DINOv2-S} & \multirow{6}{*}{$384$} & Base & -- & 186.8 & 15.9 & 202.1 \\
 &  & Bilinear $2\times$ & -- & 186.8 & 18.5 & 202.1 \\
 &  & AnyVIA $f=1$ & 0.299 & 200.1 & 16.4 & 203.3 \\
 &  & AnyVIA $f=2$ & 0.299 & 240.1 & 22.2 & 392.7 \\
 &  & NAF & 0.663 & 419.0 & 29.2 & 331.5 \\
 &  & AnyUp & 0.878 & 460.4 & 123.4 & 884.0 \\
\midrule
\multirow{6}{*}{DINOv2-B} & \multirow{6}{*}{$768$} & Base & -- & 606.3 & 31.6 & 548.7 \\
 &  & Bilinear $2\times$ & -- & 606.4 & 31.7 & 548.7 \\
 &  & AnyVIA $f=1$ & 0.299 & 620.0 & 33.7 & 549.8 \\
 &  & AnyVIA $f=2$ & 0.299 & 661.0 & 40.6 & 651.5 \\
 &  & NAF & 0.663 & 839.2 & 47.2 & 590.7 \\
 &  & AnyUp & 0.878 & 898.2 & 147.2 & 1539.0 \\
\midrule
\multirow{6}{*}{DINOv2-L} & \multirow{6}{*}{$1024$} & Base & -- & 2027.2 & 91.4 & 1444.9 \\
 &  & Bilinear $2\times$ & -- & 2027.3 & 91.5 & 1444.9 \\
 &  & AnyVIA $f=1$ & 0.299 & 2041.1 & 93.6 & 1446.1 \\
 &  & AnyVIA $f=2$ & 0.299 & 2082.8 & 101.4 & 1488.3 \\
 &  & NAF & 0.663 & 2260.6 & 107.7 & 1447.5 \\
 &  & AnyUp & 0.878 & 2331.3 & 211.3 & 2720.3 \\
\bottomrule
\end{tabular*}
\end{table}

\begin{table}[H]
\centering
\captionsetup{skip=3pt}
\caption{\textbf{\textcolor{black}{Full-model efficiency with different feature upsamplers.}} Frozen DINOv2-B, task-specific input sizes and identical task-head architectures within each benchmark.}
\label{tab:efficiency_methods}
\setlength{\tabcolsep}{5pt}
\renewcommand{\arraystretch}{0.95}
\footnotesize
\begin{tabular*}{\linewidth}{@{\extracolsep{\fill}}llrrrr@{}}
\toprule
\makecell[l]{Dataset\\Input size} & Setting & \makecell{Adapter\\params (M)$\downarrow$} & GFLOPs$\downarrow$ & \makecell{Latency\\(ms)$\downarrow$} & \makecell{Peak memory\\(MiB)$\downarrow$} \\
\midrule
\multirow{6}{*}{\makecell[l]{CART\\$512\times512$}} & Base & -- & 606.3 & 31.6 & 548.7 \\
 & Bilinear $2\times$ & -- & 606.4 & 31.7 & 548.7 \\
 & AnyVIA $f=1$ & 0.299 & 620.0 & 33.7 & 549.8 \\
 & AnyVIA $f=2$ & 0.299 & 661.0 & 40.6 & 651.5 \\
 & NAF & 0.663 & 839.2 & 47.2 & 590.7 \\
 & AnyUp & 0.878 & 898.2 & 147.2 & 1539.0 \\
\midrule
\multirow{6}{*}{\makecell[l]{Kust4K\\$512\times512$}} & Base & -- & 606.3 & 31.7 & 548.7 \\
 & Bilinear $2\times$ & -- & 606.4 & 31.8 & 548.7 \\
 & AnyVIA $f=1$ & 0.299 & 620.0 & 33.7 & 549.8 \\
 & AnyVIA $f=2$ & 0.299 & 661.0 & 40.6 & 651.5 \\
 & NAF & 0.663 & 839.2 & 47.2 & 590.7 \\
 & AnyUp & 0.878 & 898.2 & 147.7 & 1539.0 \\
\midrule
\multirow{6}{*}{\makecell[l]{UAV RGB-T 2400 / VIAC\\$512\times512$}} & Base & -- & 606.5 & 31.9 & 548.9 \\
 & Bilinear $2\times$ & -- & 607.0 & 32.0 & 548.9 \\
 & AnyVIA $f=1$ & 0.299 & 620.1 & 33.9 & 550.0 \\
 & AnyVIA $f=2$ & 0.299 & 661.6 & 40.8 & 651.7 \\
 & NAF & 0.663 & 839.9 & 47.5 & 590.9 \\
 & AnyUp & 0.878 & 898.8 & 147.4 & 1539.2 \\
\midrule
\multirow{6}{*}{\makecell[l]{DroneRGBT\\$512\times640$}} & Base & -- & 795.5 & 48.3 & 650.5 \\
 & Bilinear $2\times$ & -- & 795.5 & 48.2 & 650.5 \\
 & AnyVIA $f=1$ & 0.299 & 809.3 & 50.3 & 651.7 \\
 & AnyVIA $f=2$ & 0.299 & 850.7 & 57.5 & 657.4 \\
 & NAF & 0.663 & 1028.8 & 63.8 & 653.1 \\
 & AnyUp & 0.878 & 1169.2 & 195.5 & 1829.3 \\
\midrule
\multirow{6}{*}{\makecell[l]{KUSTDrone\\$448\times448$}} & Base & -- & 434.1 & 45.1 & 539.8 \\
 & Bilinear $2\times$ & -- & 444.1 & 45.5 & 539.8 \\
 & AnyVIA $f=1$ & 0.299 & 444.3 & 49.4 & 541.0 \\
 & AnyVIA $f=2$ & 0.299 & 485.0 & 50.5 & 641.4 \\
 & NAF & 0.663 & 618.3 & 55.0 & 597.2 \\
 & AnyUp & 0.878 & 660.9 & 132.1 & 1309.8 \\
\midrule
\multirow{6}{*}{\makecell[l]{UAV-CB\\$448\times448$}} & Base & -- & 434.1 & 44.1 & 539.8 \\
 & Bilinear $2\times$ & -- & 444.1 & 44.9 & 539.8 \\
 & AnyVIA $f=1$ & 0.299 & 444.3 & 48.6 & 540.9 \\
 & AnyVIA $f=2$ & 0.299 & 485.0 & 50.1 & 641.3 \\
 & NAF & 0.663 & 618.3 & 53.7 & 597.2 \\
 & AnyUp & 0.878 & 660.9 & 133.4 & 1309.8 \\
\midrule
\multirow{6}{*}{\makecell[l]{ATR-UMOD\\$448\times448$}} & Base & -- & 434.3 & 46.8 & 540.4 \\
 & Bilinear $2\times$ & -- & 444.4 & 46.4 & 540.4 \\
 & AnyVIA $f=1$ & 0.299 & 444.5 & 52.4 & 541.6 \\
 & AnyVIA $f=2$ & 0.299 & 485.2 & 55.9 & 642.0 \\
 & NAF & 0.663 & 618.6 & 55.9 & 597.8 \\
 & AnyUp & 0.878 & 661.1 & 133.2 & 1310.4 \\
\bottomrule
\end{tabular*}
\end{table}

\subsection{Pretraining and joint-supervision controls}
\label{app:pretraining_controls}

\noindent\textbf{\textcolor{black}{Pretraining initialization.}} We compare random and pretrained initialization
\textcolor{black}{while allowing the adapter to train downstream in both cases.} DINOv2-B remains frozen,
and the task heads and $20$-epoch schedule are matched. Tab.~\ref{tab:initialization_control}
reports results. Pretrained
initialization improves CART and Kust4K by $2.16$ and $1.96$ mIoU and KUSTDrone by $2.14$ mAP.

\begin{table}[H]
\centering
\captionsetup{skip=3pt}
\caption{\textbf{\textcolor{black}{Initialization and downstream training of the adapter.}} All rows use frozen DINOv2-B. The trainable rows isolate pretrained versus random initialization under matched training.}
\label{tab:initialization_control}
\setlength{\tabcolsep}{5pt}
\renewcommand{\arraystretch}{1.08}
\footnotesize
\begin{tabular}{@{}llccc@{}}
\toprule
Adapter initialization & Downstream adapter & \makecell{CART\\mIoU$\uparrow$} & \makecell{Kust4K\\mIoU$\uparrow$} & \makecell{KUSTDrone\\mAP$\uparrow$} \\
\midrule
No adapter (Base) & --- & 57.22 & 55.34 & 45.40 \\
Random & Trainable & 60.35 & 59.46 & 51.27 \\
Pretrained & Trainable & \textcolor{black}{\textbf{62.51}} & \textcolor{black}{\textbf{61.42}} & \textcolor{black}{\textbf{53.41}} \\
\midrule
Pretrained (Full) & Frozen & 61.43 & 58.16 & 50.04 \\
\bottomrule
\end{tabular}
\end{table}

\smallskip\noindent\textbf{Joint-supervision diagnostic.}
To complement Sec.~\ref{sec:analysis}, we decode each modality branch with the frozen
SAM2 decoder under identical box prompts. We evaluate the two individual predictions
and the sum of their mask logits on $1{,}000$ pretraining images with $2{,}998$ objects.
As shown in Tab.~\ref{tab:branch_decode}, \textcolor{black}{Joint has higher IoU than Separate for both
branches and their sum.} Summed mask IoU increases from $68.35\%$ to $69.62\%$, a gain
of $1.27$ points. The gain from summation over the stronger branch is $1.87$ points
for Joint and $1.06$ for Separate. The summed prediction outperforms both branches
on $23.6\%$ and $19.8\%$ of objects, respectively. These results describe branch
quality and coordination on the pretraining sample.

\begin{table}[H]
\centering
\captionsetup{skip=3pt}
\caption{\textbf{\textcolor{black}{Joint-supervision diagnostic on pretraining images.}}
$\Delta_{\mathrm{sum}}$ is summed mean IoU minus the stronger branch's mean IoU,
calculated from the rounded means shown. Win rate is the percentage of objects whose summed prediction
has higher IoU than both single branches.}
\label{tab:branch_decode}
\setlength{\tabcolsep}{4pt}
\renewcommand{\arraystretch}{1.08}
\footnotesize
\begin{tabular*}{\linewidth}{@{\extracolsep{\fill}}lrrrrr@{}}
\toprule
\multirow{2}{*}{Pretraining} & \multicolumn{3}{c}{Mask IoU $\uparrow$} &
\multirow{2}{*}{\makecell{$\Delta_{\mathrm{sum}}\uparrow$\\(points)}} &
\multirow{2}{*}{Win rate $\uparrow$} \\
\cmidrule(lr){2-4}
 & Visible & Infrared & Sum & & \\
\midrule
Joint (Full) & \textcolor{black}{\textbf{67.75}} & \textbf{67.34} & \textcolor{black}{\textbf{69.62}} & \textcolor{black}{\textbf{+1.87}} & \textbf{23.6} \\
Separate supervision & 67.29 & 66.52 & 68.35 & +1.06 & 19.8 \\
w/o $\mathcal{L}_{\mathrm{mask}}$ & 59.65 & 59.64 & 60.46 & +0.81 & 18.0 \\
\bottomrule
\end{tabular*}
\end{table}

\subsection{NAF pretraining controls}
\label{app:naf_pretraining}
Tab.~\ref{tab:naf_pretraining} in Sec.~\ref{sec:naf_comparison} reports the eight-benchmark
comparison. Downstream evaluation uses frozen DINOv2-B and adapters, matched task heads,
$2\times$ output grids and $20$-epoch schedules.

NAF+$\mathcal{L}_{\mathrm{crop}}$ pretrains one NAF independently per modality with
directional crop consistency. NAF+$\mathcal{L}_{\mathrm{mask}}$ replaces AnyVIA's RGE
and crop consistency with NAF's official image-guidance architecture
and global reconstruction. For this joint-mask control, all
other pretraining settings, including the mask loss and training budget, match Full.

\begin{figure}[H]
\centering
\includegraphics[width=0.70\linewidth]{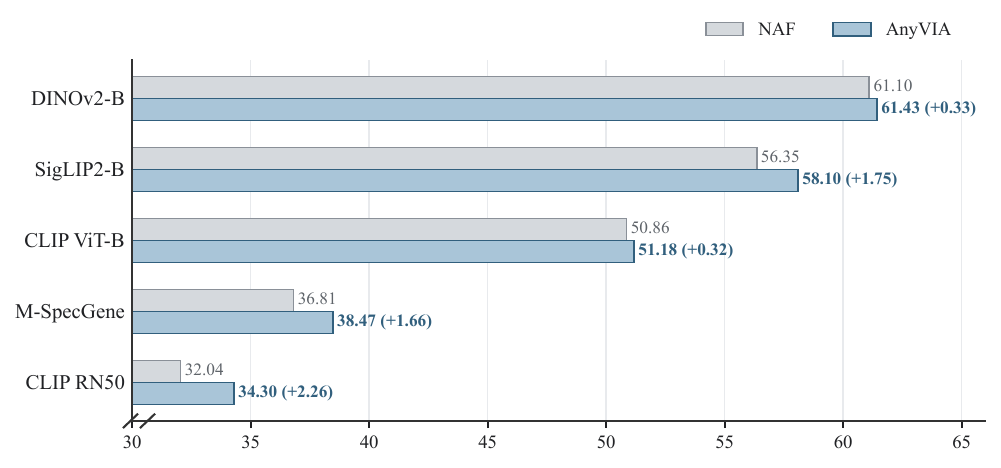}
\caption{\textbf{Comparison with official NAF on CART across encoders.}}
\label{fig:naf_comparison}
\end{figure}

\smallskip\noindent\textbf{Cross-encoder comparison with official NAF.}
We compare AnyVIA with the image-guided feature upsampler NAF on CART using the same five frozen encoders and downstream protocol. NAF uses the official pretrained weights and remains frozen during downstream training. Visible and infrared features are upsampled separately with their own images as guidance, then summed, as in AnyVIA. Fig.~\ref{fig:naf_comparison} shows gains of $0.32$--$2.26$ mIoU, averaging $1.26$ points, across transformer, convolutional, and VI-pretrained hosts.

\subsection{Comparison with dedicated RGB-T networks}
\label{app:dedicated_rgbt}
Tab.~\ref{tab:dedicated_rgbt} compares AnyVIA with dedicated RGB-T networks on the same
downstream splits. We include one representative dedicated method for each of
segmentation, counting and detection. \textcolor{black}{AnyVIA uses DINOv2-B for segmentation and
detection and CLIP RN50 for counting}, with both the encoder and AnyVIA frozen.
We use the authors' official implementations and retain their network architectures,
training objectives and optimizer settings. TUNI-Base and Free Lunch use released
pretrained weights, whereas \textcolor{black}{M$^2$D-LIF is randomly initialized}. Training lasts
$20$ epochs for TUNI-Base and Free Lunch and $20$ epochs per stage for M$^2$D-LIF.
Tab.~\ref{tab:dedicated_protocol} summarizes backbone pretraining, trainable components
and downstream protocols for these comparisons.

\begin{table}[H]
\centering
\captionsetup{skip=3pt}
\caption{\textbf{\textcolor{black}{Comparison with dedicated RGB-T networks across three tasks.}} AnyVIA uses DINOv2-B for segmentation and detection and CLIP RN50 for counting.}
\label{tab:dedicated_rgbt}
\setlength{\tabcolsep}{4pt}
\renewcommand{\arraystretch}{1.06}
\footnotesize
\begin{minipage}[t]{0.46\linewidth}
\centering
\vspace{0pt}
\textbf{(a) CART: semantic segmentation}\par\vspace{3pt}
\begin{tabularx}{\linewidth}{@{}>{\raggedright\arraybackslash}Xcr@{}}
\toprule
Method & Source & mIoU $\uparrow$ \\
\midrule
\textcolor{black}{TUNI-Base} & TCSVT~'26 & 56.52 \\
\midrule
\rowcolor{anyviarow}
\textbf{AnyVIA (Ours)} & - & 61.43 \\
\bottomrule
\end{tabularx}
\end{minipage}\hfill
\begin{minipage}[t]{0.49\linewidth}
\centering
\vspace{0pt}
\textbf{(b) DroneRGBT: crowd counting}\par\vspace{3pt}
\begin{tabularx}{\linewidth}{@{}>{\raggedright\arraybackslash}Xcrr@{}}
\toprule
Method & Source & MAE$\downarrow$ & RMSE$\downarrow$ \\
\midrule
\textcolor{black}{Free Lunch} & CVPR~'25 & 12.63 & 16.13 \\
\midrule
\rowcolor{anyviarow}
\textbf{AnyVIA (Ours)} & - & 13.40 & 15.89 \\
\bottomrule
\end{tabularx}
\end{minipage}

\par\vspace{8pt}
\begin{minipage}{\linewidth}
\centering
\textbf{(c) Object detection: mAP $\uparrow$}\par\vspace{3pt}
\begin{tabularx}{\linewidth}{@{}>{\raggedright\arraybackslash}Xcccc@{}}
\toprule
Method & Source & KUSTDrone $\uparrow$ & UAV-CB $\uparrow$ & ATR-UMOD $\uparrow$ \\
\midrule
\textcolor{black}{M$^2$D-LIF} & ICCV~'25 & 45.11 & 40.37 & 13.15 \\
\midrule
\rowcolor{anyviarow}
\textbf{AnyVIA (Ours)} & - & 50.04 & 32.55 & 14.96 \\
\bottomrule
\end{tabularx}
\end{minipage}
\end{table}

\smallskip\noindent\textbf{Semantic segmentation.}
Tab.~\ref{tab:dedicated_rgbt}(a) shows that AnyVIA with frozen DINOv2-B reaches
$61.43$ mIoU on the CART validation set, outperforming TUNI-Base
\citep{guo2026tuni} by \textcolor{black}{$4.91$ points}.

\smallskip\noindent\textbf{Crowd counting.}
Tab.~\ref{tab:dedicated_rgbt}(b) reports Free Lunch \citep{meng2025free} on the DroneRGBT test split. With frozen CLIP RN50, AnyVIA obtains
$13.40$ MAE and $15.89$ RMSE. \textcolor{black}{Free Lunch has lower MAE by $0.77$, while AnyVIA
has lower RMSE by $0.24$.}

\smallskip\noindent\textbf{Object detection.}
Tab.~\ref{tab:dedicated_rgbt}(c) compares frozen DINOv2-B+AnyVIA with M$^2$D-LIF
\citep{zhao2025rethinking} trained end to end. M$^2$D-LIF trains its RGB teacher,
infrared teacher and fusion stages for $20$ epochs each. \textcolor{black}{AnyVIA leads by $4.93$
and $1.81$ mAP points} on KUSTDrone and ATR-UMOD, respectively, while M$^2$D-LIF
\textcolor{black}{leads by $7.82$ points on UAV-CB.}

\begin{table}[t]
\centering
\captionsetup{skip=3pt}
\caption{\textbf{\textcolor{black}{Pretraining and downstream protocols for the dedicated-network comparisons.}}
Seg., det. and count denote
semantic segmentation, object detection and crowd counting.}
\label{tab:dedicated_protocol}
\setlength{\tabcolsep}{3pt}
\renewcommand{\arraystretch}{1.12}
\footnotesize
\begin{tabularx}{\linewidth}{@{}>{\raggedright\arraybackslash}p{0.13\linewidth}*{3}{>{\raggedright\arraybackslash}X}>{\columncolor{anyviarow}\raggedright\arraybackslash}X@{}}
\toprule
Item & TUNI-Base & M$^2$D-LIF & Free Lunch & AnyVIA \\
\midrule
Backbone &
TUNI encoder (Base) &
Two YOLOv8m teachers and a LIF fusion student &
Swin-T, U-Net decoder and BMG &
DINOv2-B (seg./det.)\newline CLIP RN50 (count) \\
\midrule
Backbone pretraining &
Released RGB-T weights &
None &
Released PPCA/BMG weights & Adapter: UAVRGBT235K, 10 epochs \\
\midrule
Parameters trained on target data &
Full network &
Full network &
Full network &
\textcolor{black}{Task heads only}\newline Seg.: 9.2K\newline Det.: $\approx$9.6M\newline Count: 0.25M \\
\midrule
Input &
$512\times512$  &
$448\times448$  &
Train: $224\times224$ \newline Test: $512\times640$ \newline(same as official) &
Seg.: $512\times512$\newline Det.: $448\times448$\newline Count: $512\times640$ \\
\midrule
Epochs &
20 &
20 &
20 &
20 \\
\bottomrule
\end{tabularx}
\end{table}

\end{document}